\documentclass[10pt,twocolumn,letterpaper]{article}

\usepackage[pagenumbers]{cvpr}

\usepackage{cuted} 

\usepackage{currfile} 

\usepackage{caption}

\newcommand{\lfresult}[2]{\includegraphics[width=#1,height=19mm,keepaspectratio]{#2}}

\usepackage{array}

\definecolor{cvprblue}{rgb}{0.21,0.49,0.74}
\usepackage[pagebackref,breaklinks,colorlinks,allcolors=cvprblue]{hyperref}

\def\confName{CVPR}
\def\confYear{2027}

\title{LumiField: Light Videos Like CG ---\\Video Relighting with Surface-Aligned Irradiance Fields}

\author{\smash{\begin{tabular}[t]{@{}c@{}}
        Zhuocheng Li\textsuperscript{1}, Chunyue Ma\textsuperscript{1},
        Fei Zhu\textsuperscript{1}, Meng GAI\textsuperscript{1},
        Guoping Wang\textsuperscript{1}, Sheng Li\textsuperscript{1}\\[2pt]
        \normalsize\textsuperscript{1} Peking University (pku.edu.cn) - CN
    \end{tabular}}\vphantom{Ag}}

\begin{document}
\maketitle
\begin{strip}
\centering
\begin{minipage}[t]{.27\linewidth}
 \centering
 \includegraphics[width=\linewidth]{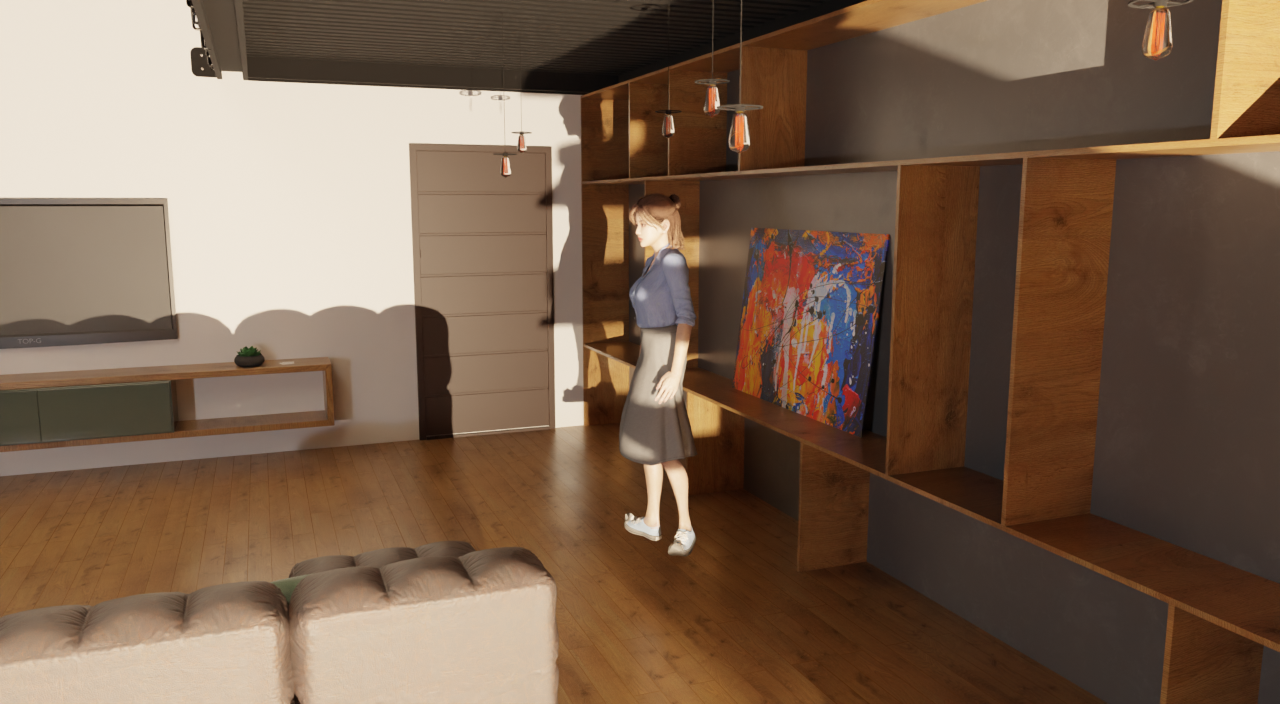}\\
 \small Source appearance
\end{minipage}\hfill
\begin{minipage}[t]{.27\linewidth}
 \centering
 \includegraphics[width=\linewidth]{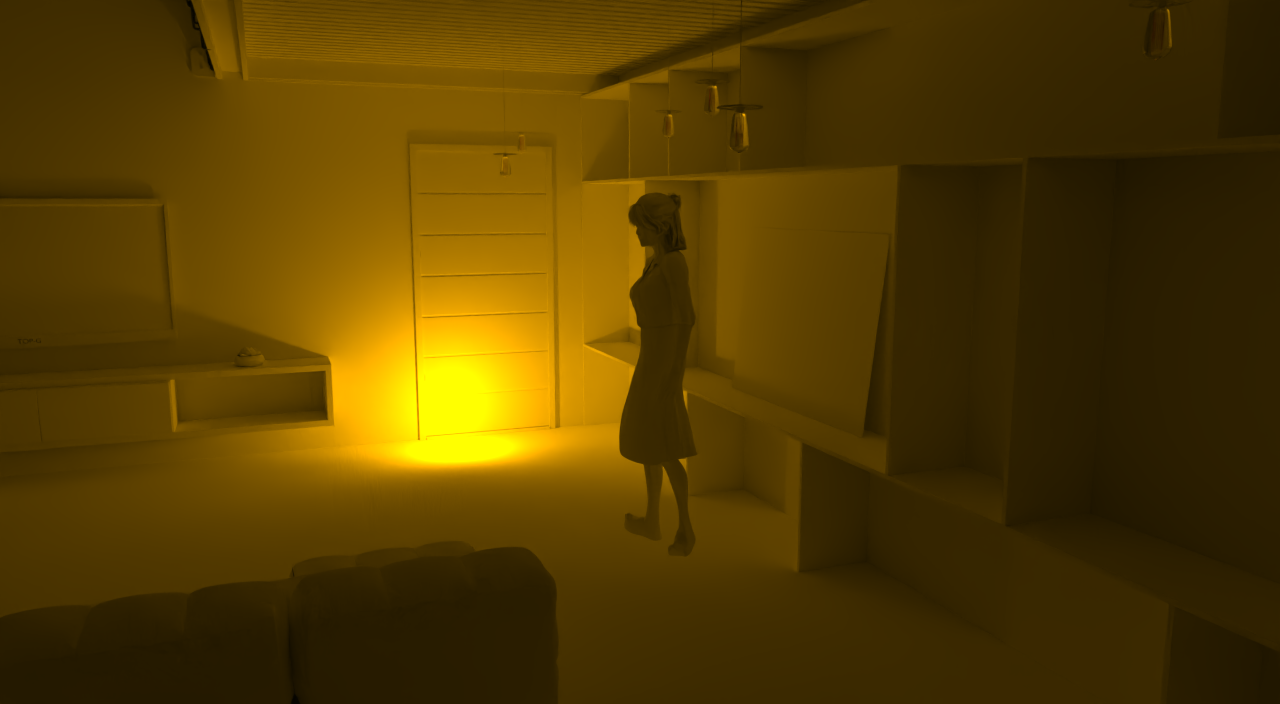}\\
 \small Target Light layer ($E/\pi$)
\end{minipage}\hfill
\begin{minipage}[t]{.27\linewidth}
 \centering
 \includegraphics[width=\linewidth]{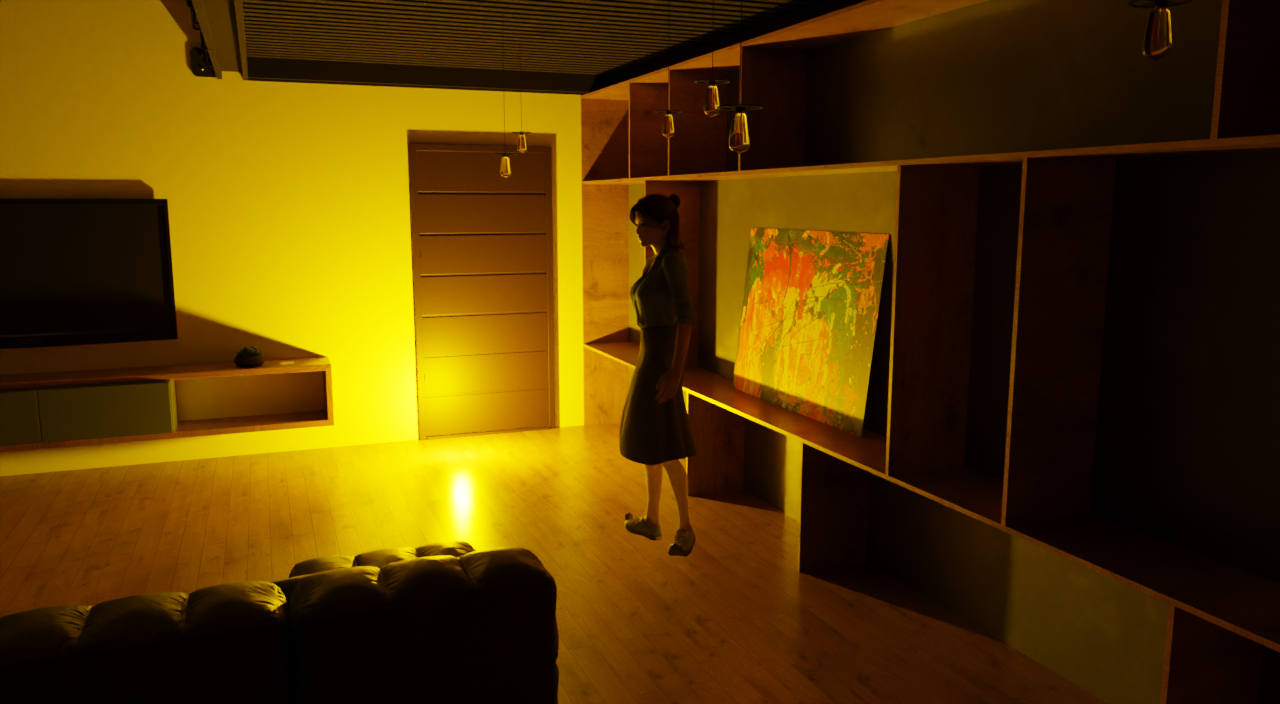}\\
 \small Target appearance
\end{minipage}\par\smallskip
\begin{minipage}[t]{.24\linewidth}
 \centering
 \includegraphics[width=\linewidth,viewport=0 0 1280 704,clip]{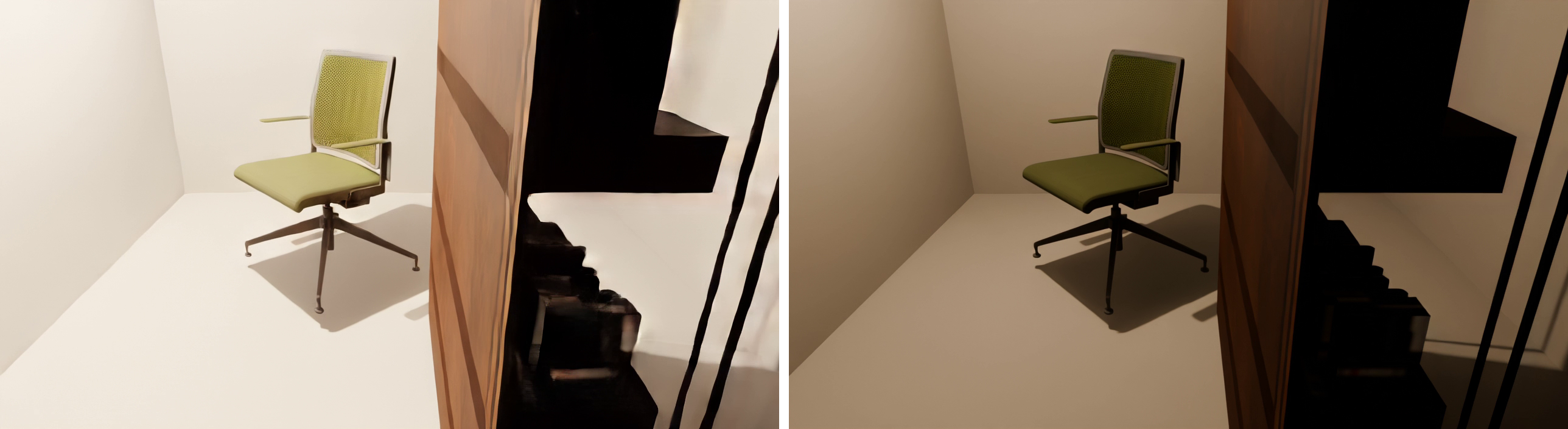}\\
 \small Light position: upper left
\end{minipage}\hfill
\begin{minipage}[t]{.24\linewidth}
 \centering
 \includegraphics[width=\linewidth,viewport=0 0 1280 704,clip]{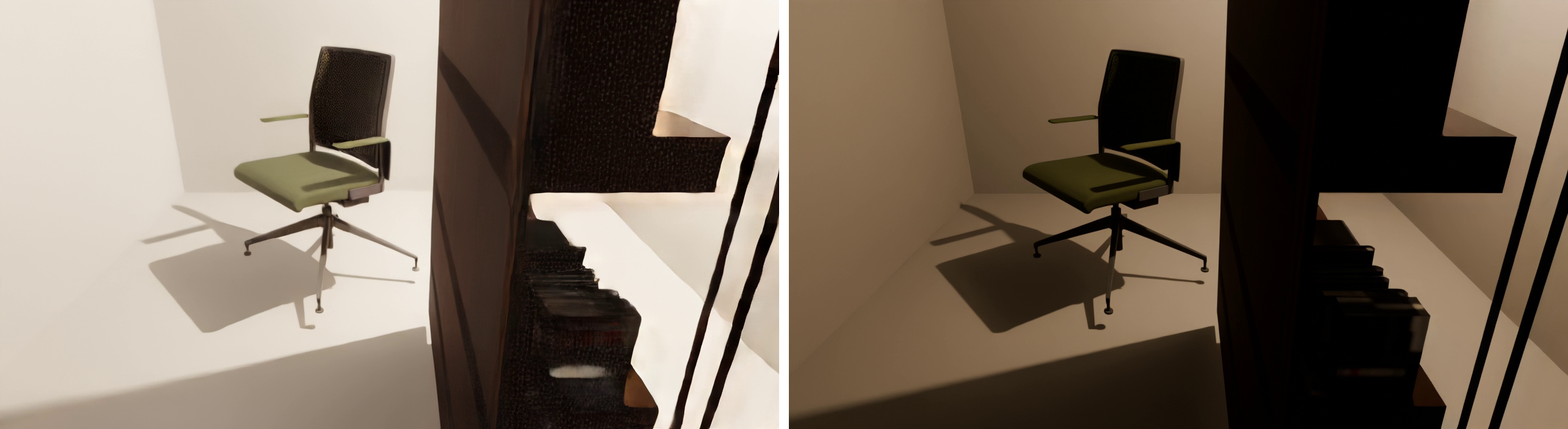}\\
 \small Light position: upper right
\end{minipage}\hfill
\begin{minipage}[t]{.24\linewidth}
 \centering
 \includegraphics[width=\linewidth,viewport=0 0 1280 704,clip]{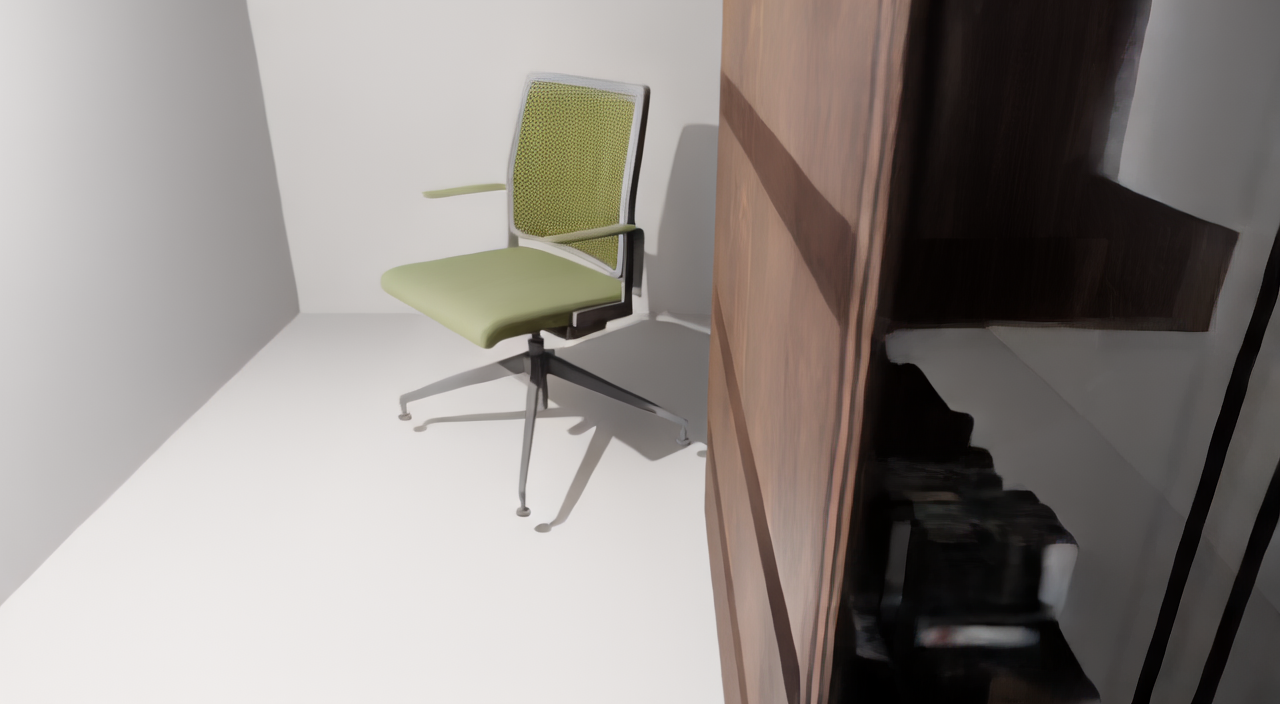}\\
 \small Light color: cool
\end{minipage}\hfill
\begin{minipage}[t]{.24\linewidth}
 \centering
 \includegraphics[width=\linewidth,viewport=0 0 1280 704,clip]{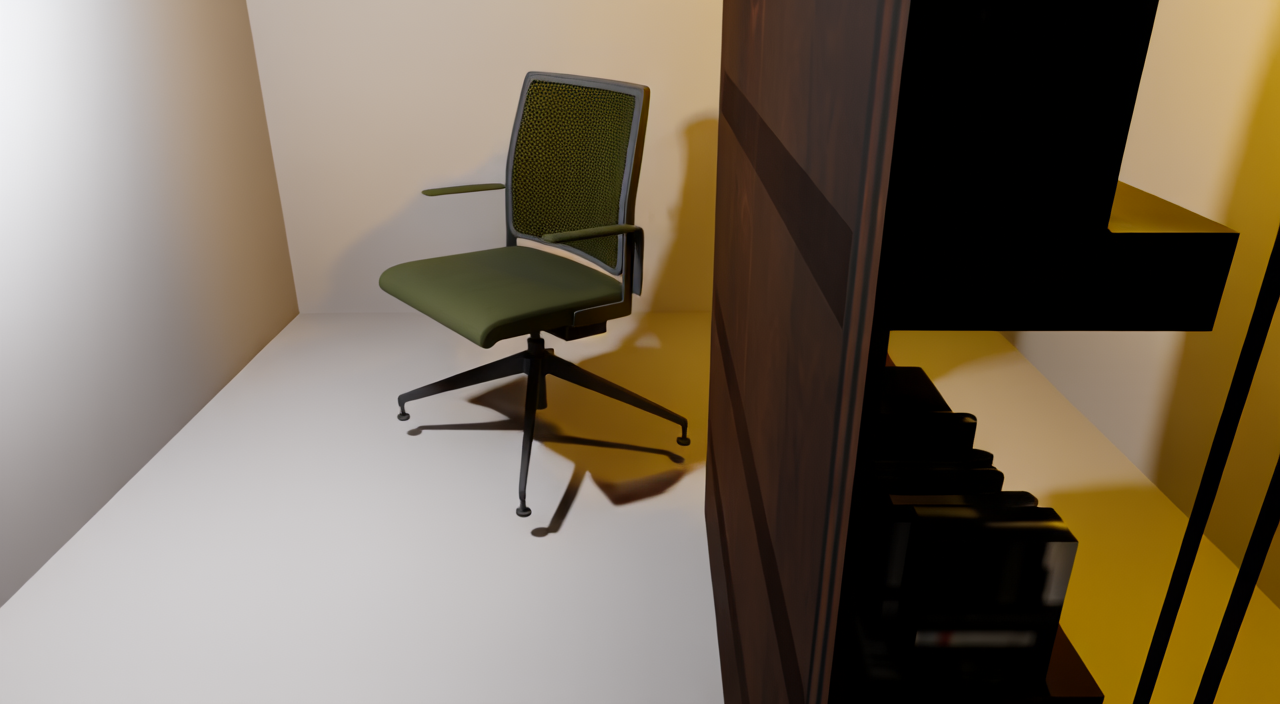}\\
 \small Composition: two lights
\end{minipage}
\captionsetup{hypcap=false}
\captionof{figure}{\textbf{Light videos like CG.} Top: aligned source,
unit-albedo target Light layer ($E/\pi$), and rendered target appearance.
Bottom: LumiField-generated edits of light position, color, and composition.
The shared surface-response interface connects editable light setups to one
video generator. The two rows illustrate the representation and its control
capability on different examples.}
\captionsetup{hypcap=true}
\label{fig:teaser}
\end{strip}

\begin{abstract}
CG lighting offers explicit control over light position, color, intensity,
and composition. Bringing this freedom to captured videos requires a
condition that conveys how edited lights interact with scene geometry while
preserving appearance and motion. We present \emph{LumiField}, a video
relighting framework built on \emph{surface-response conditioning} and
\emph{decoupled optimization}.
Its unified \emph{Light layer} represents target illumination as the outgoing
diffuse radiance $E/\pi$ of unit-albedo Lambertian surfaces, making spatial
attenuation, color, and visibility explicit independently of surface reflectance.
An independently supervised construction tower predicts this response from scene geometry
and target light parameters, querying cross-frame scene memory for
geometry-dependent illumination. A light condition adapter then
encodes the field into spatially aligned feature residuals for a frozen video
diffusion transformer, while a source-video path supplies appearance and
motion context. The shared Light-layer interface enables CG-like edits of
light position, color, intensity, multiple lights, and varied emitter setups
through the same video generator.
For evaluation, we introduce Relative Photometric
Displacement Error (RPDE), which measures lighting adherence and resists
photometric shortcuts that can inflate conventional reconstruction metrics.
Experiments show that LumiField improves PSNR by 5.41\,dB and reduces RPDE
by over 50\% relative to the best baseline for each metric.
\end{abstract}

\section{Introduction}
\label{sec:intro}

In CG, artists move lights, change color and intensity, and combine emitters
to shape illumination and shadows. Captured video should offer this freedom
while retaining appearance and motion. Diffusion models support
relighting from reference frames~\cite{wang2025relumix}, text~\cite{zeng2025lumen},
and spatial cues~\cite{peng2026lightctrl,ma2026livelight}. The challenge is to
translate explicit light edits into the intended surface changes.

Text describes lighting semantics. Appearance references mix illumination
with material color. Multi-plane conditions in
RelightMaster~\cite{bian2025relightmaster} and LiveLight~\cite{ma2026livelight}
provide spatial control, but the generator must infer their interaction
with surface orientation, distance, and visibility.
DiLightNet renders canonical-material radiance hints for image
generation~\cite{zeng2024dilightnet}. JointLight jointly denoises video RGB
and irradiance from rendered cues~\cite{lv2026jointlight}.

Our design combines surface-response conditioning with decoupled optimization.
Explicit supervision of the $E/\pi$ \emph{Light layer} separates
geometry-dependent illumination learning from prior-driven synthesis of
material appearance, detail, and temporal coherence. Training construction
through the video loss requires costly backbone backpropagation and can
reward appearance shortcuts without correct illumination. Independent field
supervision makes geometry-dependent lighting learnable under limited
resources, with a verifiable target reducing ambiguity.

\emph{LumiField} realizes this design with two specialized towers.
Supervised by rendered responses, the construction tower queries cross-frame
scene memory to predict visibility and geometry-conditioned illumination
corrections. The generation tower encodes the resulting field as spatially
aligned residuals for a frozen video diffusion transformer, with a separate
path carrying source appearance and motion.
Position, color, intensity, emitter type, and composition affect the
field consumed by the same generator, without emitter-specific generation
branches. Figures~\ref{fig:qualcontrol}-\ref{fig:lighting-suite} demonstrate
these edits and emitter configurations.

Light-condition ablations compare geometry and MPLI with rendered
and predicted responses. Controlled edits test the interface's flexibility.
We further introduce \emph{Relative
Photometric Displacement Error} (RPDE), whose target-aligned progress and
orthogonal deviation distinguish lighting adherence from photometric
shortcuts. LumiField improves PSNR by 5.41\,dB and reduces RPDE by over 50\%
relative to the strongest respective baselines.

Our contributions are threefold.
\begin{itemize}
\item \textbf{A surface-aligned lighting paradigm for CG-style video relighting}. LumiField translates edits to 3D lighting setups into a unified representation of how the target illumination falls on scene surfaces. By separating target illumination from source appearance, this representation lets a single video generator apply diverse lighting edits using the source video to preserve content and motion.

\item \textbf{Cross-frame construction of target surface illumination}. LumiField combines a physics-based lighting prior with scene geometry aggregated across frames to estimate how edited 3D lights illuminate visible surfaces. Rendered Light layers directly supervise this prediction, allowing the illumination model to be trained independently of the video generator.

\item \textbf{A diagnostic metric for spatial lighting adherence}. We introduce Relative Photometric Displacement Error (RPDE) to assess how faithfully a relit video follows the requested spatial changes in illumination. Using the source video as a common reference, RPDE measures both the amount of change achieved along the target direction and the magnitude of off-target changes.
\end{itemize}

\section{Related Work}
\label{sec:related}

\paragraph{Generative video relighting.}
Diffusion methods control lighting through appearance, language, and spatial
conditions. IC-Light imposes consistency under mixtures of illumination and
supports text- and background-conditioned image
relighting~\cite{zhang2025iclight}. For video, ReLumix propagates a relit
reference frame~\cite{wang2025relumix}, while Lumen uses text for relighting
and background replacement~\cite{zeng2025lumen}. Light-A-Video combines image
relighting and a video prior through consistent light attention and progressive
fusion~\cite{zhou2025lightavideo}. LightCtrl uses trajectory-conditioned light
maps and geometry-aware latent fusion~\cite{peng2026lightctrl}.
UniLumos uses geometry feedback and path consistency~\cite{liu2025unilumos}.
Light-X controls viewpoint and lighting~\cite{liu2025lightx}.
FlashRelight relights dynamic portraits~\cite{sheng2026flashrelight}.

\paragraph{Irradiance and transport representations.}
Illumination cones characterize lighting combinations~\cite{belhumeur1998illumination}.
Spherical harmonics compactly encode diffuse irradiance~\cite{ramamoorthi2001irradiance}.
Probe fields support dynamic global illumination~\cite{majercik2019ddgi}.
Neural transfer fields enable relightable view synthesis~\cite{lyu2022nrtf}.
DiffusionRenderer learns inverse and forward rendering through
G-buffers~\cite{liang2025diffusionrenderer}. RelightMaster introduces
Multi-plane Light Images (MPLI) and a Light Image Adapter for pretrained
video diffusion transformers, supporting multiple lights and unseen
setups~\cite{bian2025relightmaster}. LiveLight uses depth-indexed
Multi-Plane Light Irradiance maps for interactive streaming~\cite{ma2026livelight}.

\paragraph{Surface-response-guided generation.}
DiLightNet renders canonical-material radiance hints on estimated geometry
and combines them with image features to guide image
generation~\cite{zeng2024dilightnet}. JointLight constructs path-traced
irradiance cues and jointly denoises RGB and irradiance with asynchronous
noise schedules and domain matching~\cite{lv2026jointlight}.
LumiField learns target-field construction separately: cross-frame scene
memory supports visibility and illumination prediction, and the absolute
$E/\pi$ field guides a frozen video transformer through residual
injection~\cite{zhang2023controlnet}. A separate source-video path supplies
appearance and motion. Rendered and predicted fields share the same generator,
with diverse light edits expressed through one interface.

\paragraph{Lighting similarity metrics.}
PSNR, SSIM~\cite{wang2004ssim}, and LPIPS~\cite{zhang2018lpips} evaluate
reconstruction or perceptual similarity. Lighting-estimation studies show
that these measures need not match human lighting judgments~\cite{giroux2024perceptual}.
Hi-Light's Light Stability Score evaluates temporal brightness
fluctuations~\cite{liu2026hilight}. More directly, 3DLP introduces SIE and LFE
to compare standardized image ratios and their spatial gradients under real
lighting changes~\cite{kuchler2026lighting}. Standardization removes global
photographic and light-intensity differences. RPDE instead retains the
magnitude of the requested displacement in its projected photometric space.
Directional CLIP compares semantic editing directions~\cite{gal2022nada},
while scale-invariant log errors and signal projection metrics provide
established tools for nuisance removal and error
diagnosis~\cite{eigen2014depth,leroux2019sdr}. RPDE applies these principles
to source-referenced lighting adherence, with input-copy normalization and
diagnostics of progress and off-target deviation.

\section{Methodology}
\label{sec:method}

\begin{figure*}[t]
 \centering
 \includegraphics[width=\textwidth]{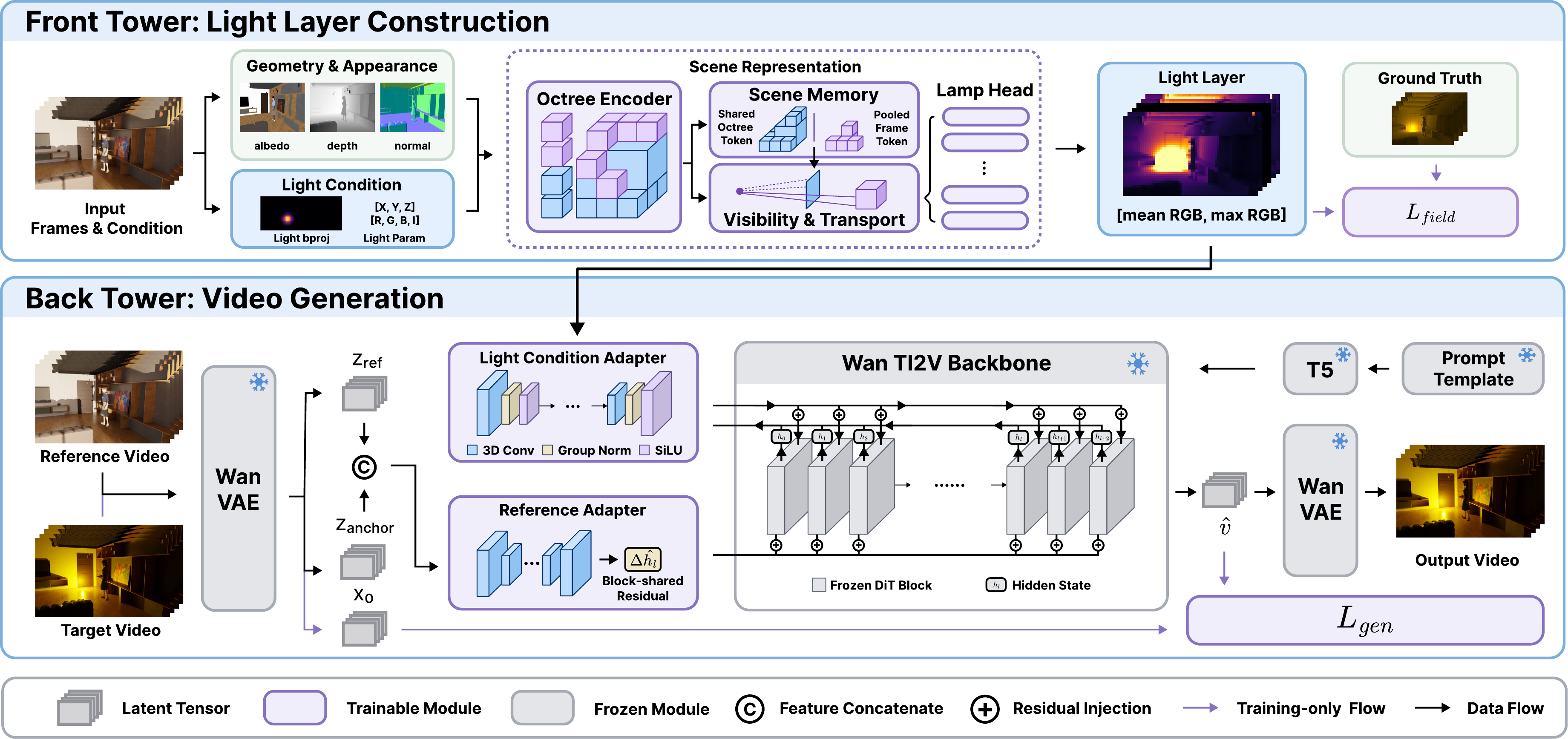}
 \caption{LumiField connects Light layer construction and video generation.
 Scene geometry, target light parameters, and cross-frame scene memory
 inform the target irradiance field. A light condition adapter encodes the
 field into spatially aligned feature residuals for a frozen video diffusion
 transformer. Source-video features provide appearance and motion context.}
 \label{fig:arch}
\end{figure*}

LumiField separates lighting construction from video synthesis through a
surface-response interface (Figure~\ref{fig:arch}). Given source video
$A=\{I^A_t\}_{t=1}^{T}$, geometry $\mathcal G$, and lighting $\mathcal L^B$,
the construction tower predicts target encoding $\widehat F^B$ for
source-conditioned video synthesis.

\subsection{Surface-Aligned Irradiance Fields}
\label{sec:interface}

\paragraph{The Light layer.}
For a Lambertian surface with albedo $a_c(x)$, the outgoing diffuse radiance
in channel $c$ is
\begin{equation}
 I_c(x)=a_c(x)L_c(x),\qquad L_c(x)=\frac{E_c(x)}{\pi}.
 \label{eq:diffuse}
\end{equation}
We call $L=E/\pi$ the \emph{Light layer}: the response of the scene under
unit diffuse albedo. Irradiance includes surface orientation, source distance,
power, color, and visibility. Parameterizing this response over visible surfaces
in image coordinates gives the generator a spatially explicit illumination
condition independent of surface albedo. The field remains an absolute target
condition, retaining the effects of lighting intensity across frames.

We distinguish physical Light layer $L$, its discrete encoding $F$,
and construction-tower prediction $\widehat F$. On a $36\times64$
image-aligned grid, cell $C_{ij}$ has the six-channel encoding
\begin{equation}
 \begin{split}
 F_t(i,j)&=[\mu_t(i,j),m_t(i,j)],\\
 \mu_t(i,j)&=\frac{1}{|C_{ij}|}\sum_{x\in C_{ij}}L_t(x),\\
 m_{t,c}(i,j)&=\max_{x\in C_{ij}}L_{t,c}(x).
 \end{split}
 \label{eq:layer}
\end{equation}
Mean RGB channels describe distributed illumination, while peak channels
retain concentrated responses attenuated by averaging. Rendered channels
satisfy $0\leq\mu_{t,c}\leq m_{t,c}$. This ordering is a supervision target
for the learned prediction. The input transform
$\psi(F)=\log(1+F)$ compresses dynamic range while retaining magnitude
differences. Rendered $L$ defines the target $F$. The tower predicts
$\widehat Z=\log(1+\widehat F)$, and the adapter consumes either
$\psi(F)$ or $\psi(\widehat F)$ through the same interface.

\subsection{Geometry-Aware Light Layer Construction}
\label{sec:construction}

The construction tower predicts the target encoding
\begin{equation}
 \widehat F^B_t=G_\eta(A,\mathcal G,\mathcal L^B)_t,
 \label{eq:estimator}
\end{equation}
where $\mathcal G$ comprises albedo, depth, normals, and camera-derived
surface positions. The lighting setup specifies source positions, powers,
and colors. These inputs determine how each light interacts with the scene.
Training uses renderer-provided geometry and albedo. At inference,
DiffusionRenderer supplies albedo and normals, while
MoGe-2~\cite{wang2025moge2} provides metric depth for surface reconstruction.

\paragraph{Cross-frame scene memory.}
Given camera intrinsics and camera-to-scene poses, depth cells are
back-projected into a common 3D frame. Normals and light positions
use the same frame. Image-aligned features combine appearance and geometry
with encoded scene positions and normals. Pooled features from sampled
frames carry their aggregated scene positions, while all frames share the
octree bounds and occupied-cell tokens. A higher-resolution geometry branch
supplies boundary detail. Target-frame queries combine scene position,
normal, and per-light geometry, then jointly attend to the pooled and octree
tokens. Shared 3D coordinates connect cross-frame observations. Attention
retrieves spatial context from this history of observed geometry, with
validity masks excluding unsupported cells. Moving surfaces contribute
observations at their scene positions.

\paragraph{Geometry-conditioned illumination corrections.}
For each surface cell, $\mathbf h_t^{\mathrm{mem}}$ is the retrieved context and $q_t$ the
query after residual memory attention and a feed-forward update.
Both the visibility and illumination correction heads therefore receive
cross-frame context through $q_t$. The output head also receives $\mathbf h_t^{\mathrm{mem}}$
separately. With light direction $d_{tk}$ and encoded attributes $l_k$,
we obtain
\begin{equation}
 \begin{split}
 V_{tk}&=\operatorname{sigmoid}(\mathcal V_\eta(q_t,d_{tk})),\\
 C_t&=\sum_k w_k V_{tk}\,\mathcal T_\eta(q_t,l_k),\\
 \widehat Z_t&=\operatorname{Rep}_2[\operatorname{Cal}(P_t)+C_t]\\
 &\quad+\mathcal H_\eta(q_t,\mathbf h_t^{\mathrm{mem}},\phi_V(V_t),\phi_C(C_t),\phi_P(P_t)).
 \end{split}
 \label{eq:field-construction}
\end{equation}
Here $P_t$ is the analytic diffuse prior in log space, $w_k$ weights
light power, and $\operatorname{Cal}$ is a learned affine calibration.
The embeddings $\phi$ feed visibility, correction, and prior features to
the output head $\mathcal H_\eta$. $\operatorname{Rep}_2$ duplicates RGB
for the mean and peak channels of $\widehat Z_t=\log(1+\widehat F_t)$.
The target encoding $F_t$ discretizes the physical response $L_t$ in linear space.
Prediction takes place in log-transformed encoding space. The additive
corrections in Eq.~\ref{eq:field-construction} parameterize the learned
estimate in this encoding space. Physical irradiance addition is defined
in the linear domain.
Lighting parameters set requested illumination, while scene-conditioned
features predict visibility weights and corrections to the prior.

\paragraph{Field supervision.}
We supervise the constructed encoding against rendered Light layers on valid
surface cells. Reconstruction uses log-space mean and peak channels, with
auxiliary supervision of the intermediate illumination prediction. Same-frame pairs
under different target lights supervise both the difference between fields
and its magnitude. These terms train absolute field construction and response
to changes in the lighting setup. Appendix details the losses and architecture.

\subsection{Field-Conditioned Video Generation}
\label{sec:generation}

\paragraph{Light condition adapter.}
The adapter processes $\psi(F^B)$ with spatiotemporal convolutions and aligns
the resulting features with the video transformer's token grid. In parallel,
an attention readout pools target light tokens. For token $i$, the combined
condition is
\begin{equation}
 c_i=\operatorname{sigmoid}(g_F)f_i+
     \operatorname{sigmoid}(g_S)s_i,
 \label{eq:fusion}
\end{equation}
where $f_i$ carries spatial field features and $s_i$ carries pooled light
context. The same adapter consumes rendered or constructed Light layers.

\paragraph{Source-video context and residual injection.}
A reference path encodes the full source-video latent sequence on the target
timeline. Its patch features supply appearance and motion context alongside
the lighting condition. At block $l$, the hidden state is updated as
\begin{equation}
 h_{l+1,i}=\mathcal B_l(h_l)_i+
 \gamma_{l,i}(\sigma,c_i)W_{j(l)}c_i+r^A_{l,i},
 \label{eq:injection}
\end{equation}
where $\mathcal B_l$ is a frozen transformer block, $\gamma$ is a learned
noise- and condition-dependent gate, and $r^A$ is the reference residual.
Independent heads use $j(l)=l$. Group sharing assigns a head to consecutive
blocks. Both lighting and reference paths follow this assignment.
The conditioning paths are trained while the backbone and VAE remain frozen.

\paragraph{Generation objective.}
For target latent $z_0$, noise $\epsilon$, and noise level $\sigma$, we form
$z_\sigma=(1-\sigma)z_0+\sigma\epsilon$ and predict velocity
$v^*=\epsilon-z_0$, following Wan's flow parameterization.
We train with noise-weighted flow matching and source-structure regularization:
\begin{equation}
 \begin{split}
 \mathcal L_{\rm gen}
 &=\mathbb E_{z_0,\epsilon,\sigma}\big[
 (1+\sigma^2)\|v_\theta-v^*\|_2^2\\
 &\qquad+0.05\,\mathcal L_{\rm struct}(\widehat z_0,z^A)\big],
 \end{split}
 \label{eq:objective}
\end{equation}
where $\widehat z_0=z_\sigma-\sigma v_\theta$ and $z^A$ is
the source-video latent sequence.
The structure term compares per-frame standardized channel-mean
latent maps with the source.
Appendix gives encoder sizes, head assignments,
and training details.

\subsection{Relative Photometric Displacement Error}
\label{sec:metric}
\label{sec:displacement}

RPDE measures spatial lighting-change adherence modulo global exposure
and albedo-correlated components.
For positive channel radiances in the diffuse model,
\begin{equation}
 \log I^B_c-\log I^A_c=\log E^B_c-\log E^A_c.
 \label{eq:logratio}
\end{equation}
Cancellation is exact per radiance channel, and in luminance for achromatic
albedo or channel-proportional illumination changes. Chromatic albedo
combined with a spectral lighting change makes luminance cancellation approximate.
With linear-RGB luminance $Y$,
let $\ell(I)=\log(Y(I)+\varepsilon)$, where $\varepsilon=10^{-4}$.
On the same valid pixels, the realized and
requested changes are
\begin{equation}
 u_0=\ell(\widehat I)-\ell(I^A),\qquad
 v_0=\ell(I^B)-\ell(I^A).
 \label{eq:rawdisplacements}
\end{equation}

\paragraph{Projected photometric space.}
Let $r=\log(Y(a)+\varepsilon)$ denote the scene albedo pattern.
We remove the constant direction and the direction associated with $r$:
\begin{equation}
 D=[\mathbf1,r],\quad Q=\mathrm{Id}-DD^\dagger,\quad
 u=Qu_0,\quad v=Qv_0.
 \label{eq:quotient}
\end{equation}
We remove uniform log-exposure~\cite{eigen2014depth} and the fixed log-albedo
direction. Additional albedo projection removes
2.4--2.9\% of raw target-change energy (Appendix).

\paragraph{Relative error and diagnostic coordinates.}
Scoring requires 1,000 valid pixels and projected energy
$\|v\|_2^2\ge10^{-12}$ before normalization.
Target projection gives
\begin{equation}
 \alpha=\frac{\langle u,v\rangle}{\|v\|_2^2},\quad
 w=u-\alpha v,\quad \kappa=\frac{\|w\|_2}{\|v\|_2}.
 \label{eq:decomposition}
\end{equation}
Following signal-error diagnosis~\cite{leroux2019sdr}, $\alpha$ measures
target-aligned progress and $w\perp v$ off-target deviation. We define
\begin{equation}
 \boxed{\operatorname{RPDE}=\frac{\|u-v\|_2}{\|v\|_2}
       =\sqrt{(\alpha-1)^2+\kappa^2}.}
 \label{eq:rpde}
\end{equation}
The requested displacement normalizes the error: input copy scores one,
and a target match scores zero. Values $0<\alpha<1$, $\alpha>1$, and
$\alpha<0$ indicate under-editing, overshoot, and reversal. $\kappa$ measures
off-target deviation. Scores are computed per frame and then averaged.
Appendix gives the proof and local transport diagnosis.

\section{Experiments}
\label{sec:experiments}

\subsection{Experimental Setup}
\label{sec:protocol}

\paragraph{Data and comparisons.}
Our paired synthetic videos vary lighting while preserving content, cameras,
and motion. We compare all methods on 64 test sequences across unseen scenes. Baselines are
LiveLight, DiffusionRenderer, IC-Light, LightCtrl, and Light-A-Video.
RelightMaster~\cite{bian2025relightmaster} is excluded from Table~\ref{tab:main}
because its implementation and model weights are not publicly available.
See the Appendix for additional Light-layer prediction evaluation on 3D-FRONT.
All methods receive the same source videos and target lighting requests
through their supported input interfaces. A common evaluator scores every
output against the same aligned target frames. The Appendix details input
conversion and the sampling-seed and sequence-level statistical reporting protocol.

\paragraph{Implementation and metrics.}
We freeze Wan2.2-TI2V-5B and its VAE~\cite{wan2025,wan2025wan22}, and train
the light condition adapter and source-video path (18.44M parameters).
Field supervision trains illumination construction without video-backbone
backpropagation. The Appendix separates the two towers' training costs.
Generation uses predicted Light layers, 40 UniPC steps, shift 5.0, and
guidance 1.0. All metrics use common spatial support.

\subsection{Video Relighting Results}
\label{sec:comparison}

\begin{table*}[t]
 \centering
 \small
 \setlength{\tabcolsep}{3pt}
 \caption{Video relighting comparison with reconstruction, change, and lighting-adherence metrics.
 $E_\Delta^{\mathrm{norm}}$ measures target-normalized temporal-difference error.
 A frozen frame scores 1 (protocol in Appendix).
 $\alpha$ measures target-aligned progress and $\kappa$ target-orthogonal deviation.
 LumiField uses predicted Light layers from its construction tower.
 $\alpha$, $\kappa$, and RPDE are averaged independently over frames.
 Eq.~\eqref{eq:rpde} holds per frame, not after averaging its coordinates.
}
 \label{tab:main}
 \begin{tabular}{@{}p{0.22\textwidth}*{7}{>{\centering\arraybackslash}p{\dimexpr(\textwidth-0.22\textwidth-14\tabcolsep)/7\relax}}@{}}
 \toprule
 & \multicolumn{2}{c}{Reconstruction}
 & \multicolumn{1}{c}{Temporal}
 & \multicolumn{4}{c}{Lighting adherence}\\
 \cmidrule(lr){2-3}\cmidrule(lr){4-4}\cmidrule(lr){5-8}
 Method & PSNR$\uparrow$ & SSIM$\uparrow$
 & $E_\Delta^{\mathrm{norm}}\downarrow$
 & RPDE$\downarrow$ & $\alpha$ & $\cos\theta$ & $\kappa$\\
 \midrule
 DiffusionRenderer & 11.72 & 0.495 & 1.491 & 1.647 & 0.596 & 0.384 & 1.557\\
 LiveLight & 12.19 & 0.461 & 1.528 & 1.371 & 0.374 & 0.308 & 1.166\\
 IC-Light-B (light map) & 11.94 & 0.556 & 2.064 & 1.046 & 0.065 & 0.148 & 0.433\\
 IC-Light-T (text) & 11.05 & 0.502 & 7.071 & 1.393 & 0.131 & 0.135 & 1.028\\
 IC-Light-A (gradient) & 9.34 & 0.459 & 7.362 & 1.634 & 0.273 & 0.210 & 1.394\\
 LightCtrl & 9.22 & 0.333 & 3.048 & 2.217 & 0.498 & 0.247 & 2.106\\
 Light-A-Video & 9.00 & 0.380 & 1.810 & 1.790 & 0.483 & 0.298 & 1.656\\
 \midrule
 LumiField & \textbf{17.60} & \textbf{0.737} & \textbf{0.878} & \textbf{0.471} & 0.901 & 0.884 & 0.455\\
 \bottomrule
 \end{tabular}
\end{table*}

\begin{figure*}[t]
\centering
\setlength{\tabcolsep}{2pt}
\renewcommand{\arraystretch}{1.0}
\newlength{\lfpanelwidth}
\setlength{\lfpanelwidth}{\dimexpr(\textwidth/6-2\tabcolsep)\relax}
\begin{tabular*}{\textwidth}{@{}p{\lfpanelwidth}p{\lfpanelwidth}p{\lfpanelwidth}p{\lfpanelwidth}p{\lfpanelwidth}p{\lfpanelwidth}@{}}
{\scriptsize Source} & {\scriptsize LiveLight} & {\scriptsize DiffusionRenderer}
& {\scriptsize IC-Light} & {\scriptsize LumiField} & {\scriptsize Target}\\
\lfresult{\lfpanelwidth}{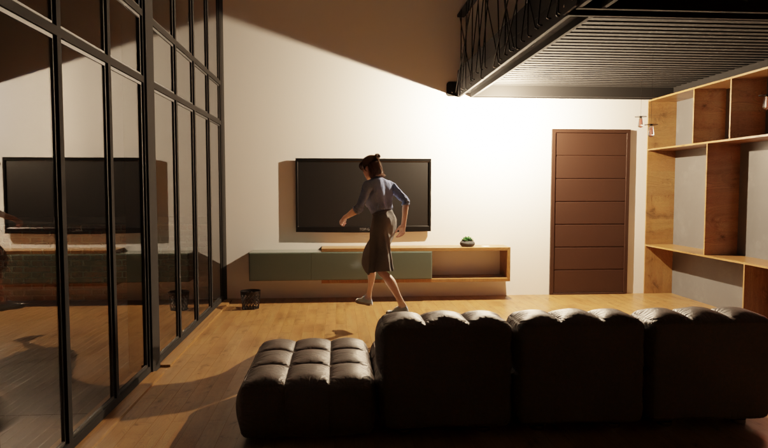} &
\lfresult{\lfpanelwidth}{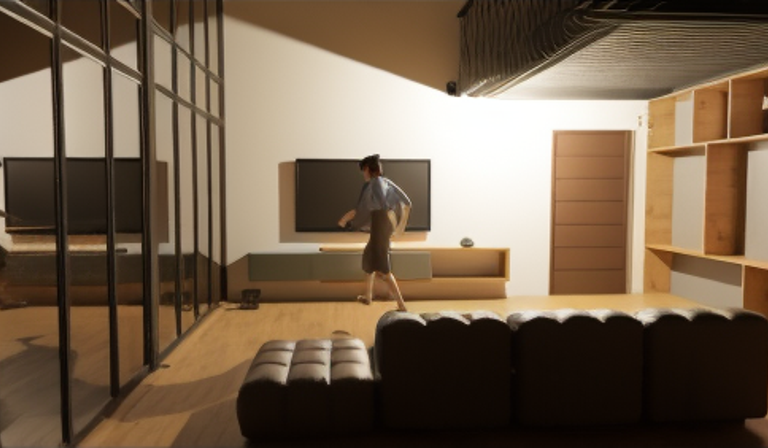} &
\lfresult{\lfpanelwidth}{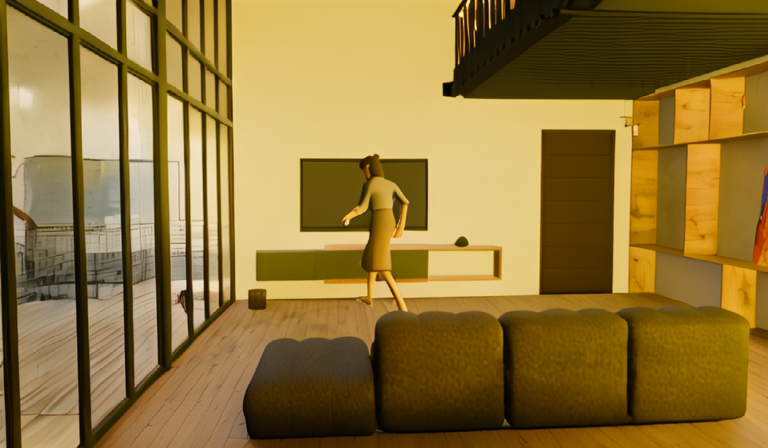} &
\lfresult{\lfpanelwidth}{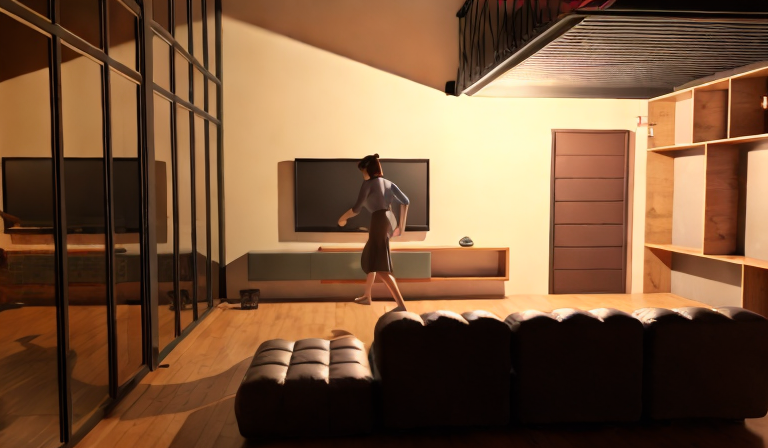} &
\lfresult{\lfpanelwidth}{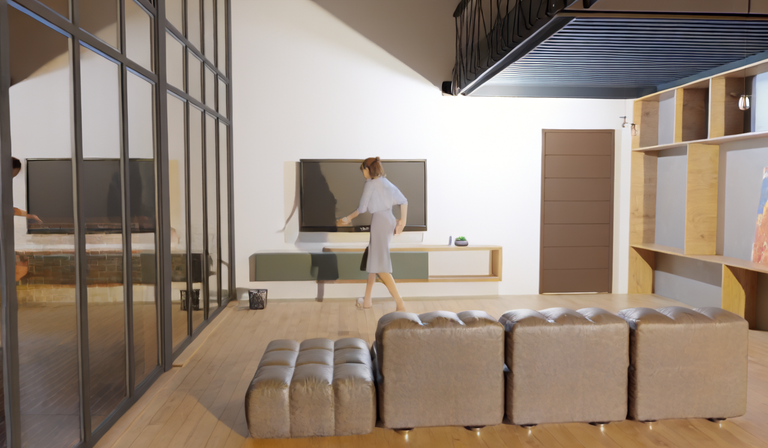} &
\lfresult{\lfpanelwidth}{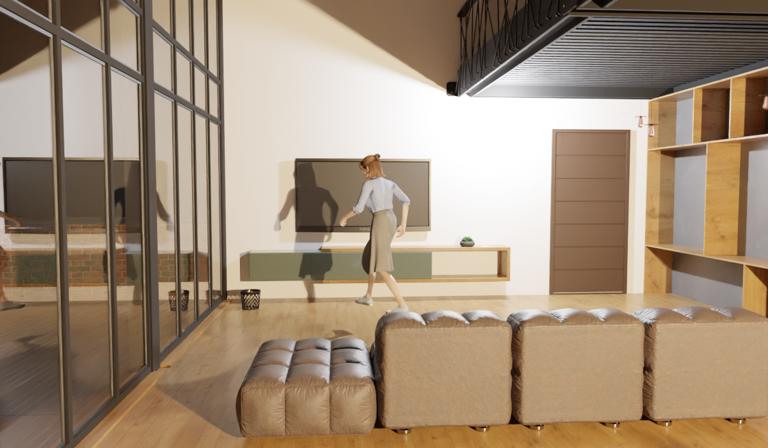}\\
\lfresult{\lfpanelwidth}{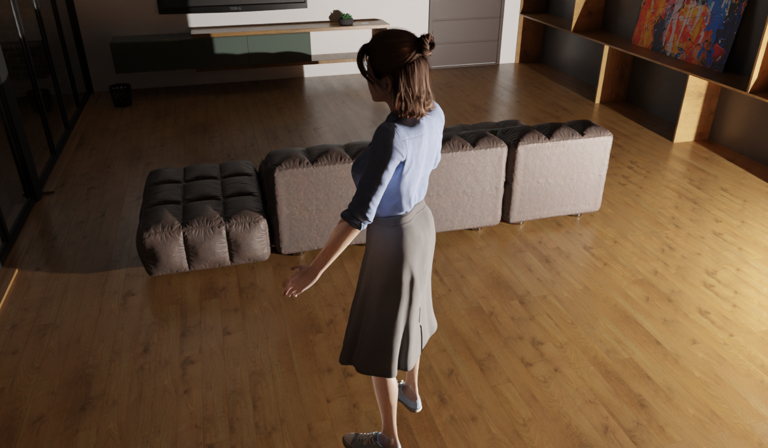} &
\lfresult{\lfpanelwidth}{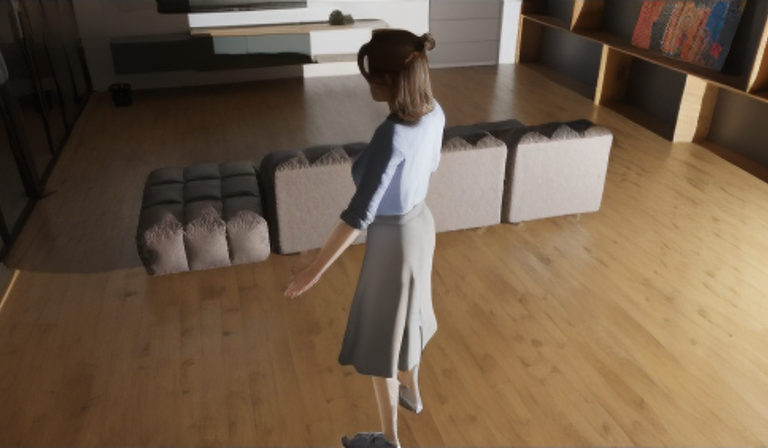} &
\lfresult{\lfpanelwidth}{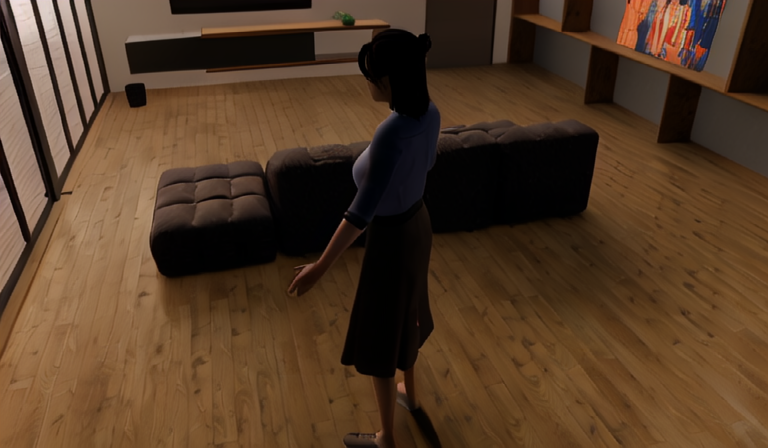} &
\lfresult{\lfpanelwidth}{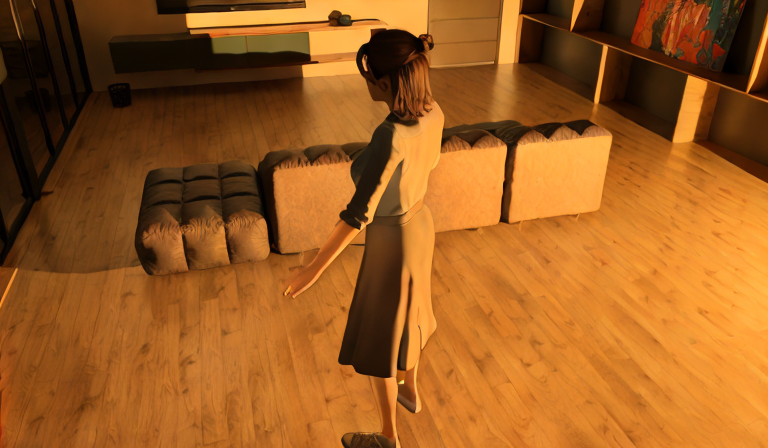} &
\lfresult{\lfpanelwidth}{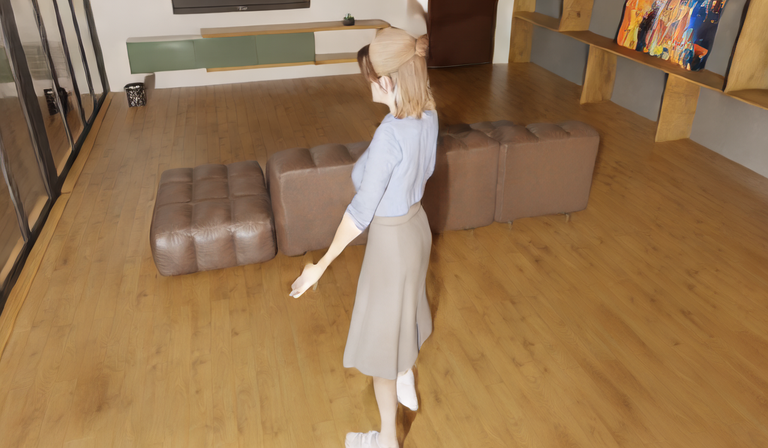} &
\lfresult{\lfpanelwidth}{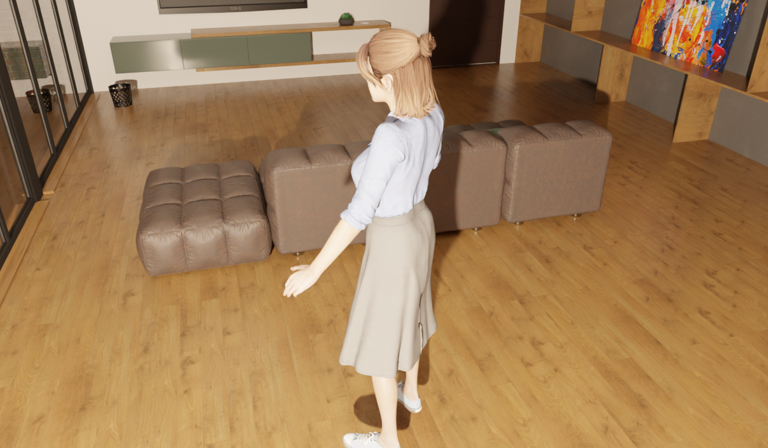}\\
\end{tabular*}
\caption{Video relighting comparison on two sequences, one per row.
From left to right: source video, LiveLight, DiffusionRenderer, IC-Light,
LumiField, and target video.}
\label{fig:qualcomparison}
\end{figure*}

\begin{table}[!t]
 \centering
\caption{Light-condition ablation on Table~\ref{tab:main}'s test set.
 Generation-tower budgets are matched. Geometry and MPLI inputs are analytic.
 Rendered and predicted $E/\pi$ use the same fixed generator.}
 \label{tab:fieldproviders}
 \label{tab:core-decomposition}
 \small
 \setlength{\tabcolsep}{1.5pt}
 \begin{tabular*}{\columnwidth}{@{\extracolsep{\fill}}lrrrrr}
 \toprule
 Condition & PSNR$\uparrow$ & SSIM$\uparrow$ & RPDE$\downarrow$ & $\alpha$ & $\kappa$\\
 \midrule
 Source copy & 11.16 & 0.682 & 1.000 & 0.000 & 0.000\\
 Direct geometry & 15.72 & 0.563 & 1.034 & 0.445 & 0.873\\
 MPLI & 10.60 & 0.531 & 0.876 & 0.557 & 0.756\\
 Rendered $E/\pi$ & \textbf{19.67} & \textbf{0.754} & \textbf{0.430} & \textbf{0.916} & \textbf{0.421}\\
 Predicted $E/\pi$ & 17.60 & 0.737 & 0.471 & 0.901 & 0.455\\
 \bottomrule
 \end{tabular*}
\end{table}

\begin{table}[!t]
 \centering
 \small
 \setlength{\tabcolsep}{3pt}
 \caption{Construction-tower ablations over two seeds. Scene memory
 and its dependent visibility branch are removed jointly.}
 \label{tab:front-ablation}
 \begin{tabular*}{\columnwidth}{@{\extracolsep{\fill}}lrr@{}}
 \toprule
 Configuration & Log-RMSE$\downarrow$ & Corr.$\uparrow$\\
 \midrule
 \multicolumn{3}{l}{\textbf{(a) Supervision Ablation}}\\
 No prior, no pair loss & 0.4015 & 0.6888\\
 Prior, no pair loss & \textbf{0.1995} & 0.834\\
 Prior + pair loss & 0.2011 & \textbf{0.856}\\
 \midrule
 \multicolumn{3}{l}{\textbf{(b) Module Ablation}}\\
 w/o Octree & 0.2306 & 0.818\\
 w/o Scene Memory \& Visibility & 0.2273 & 0.816\\
 w/o Illumination Correction & 0.2763 & 0.736\\
 Full Model & \textbf{0.2011} & \textbf{0.856}\\
 \bottomrule
 \end{tabular*}
\end{table}

\begin{table}[!t]
\centering
\small
\setlength{\tabcolsep}{3pt}
\caption{Generation-path ablation: dependence of the trained LumiField on lighting and source-video conditioning. Light and Reference denote the corresponding adapters.}
\label{tab:back-ablation}
\begin{tabular*}{\columnwidth}{@{\extracolsep{\fill}}lrrr@{}}
\toprule
Configuration & PSNR$\uparrow$ & Copy & Gain$\uparrow$\\
\midrule
Full Model & \textbf{17.60} & 11.16 & $\mathbf{+6.44}$\\
w/o Light & 12.72 & 11.16 & $+1.56$\\
w/o Reference & 15.06 & 11.16 & $+3.90$\\
w/o both & 10.94 & 11.16 & $-0.22$\\
\bottomrule
\end{tabular*}
\smallskip
\begin{tabular*}{\columnwidth}{@{\extracolsep{\fill}}lrrrr@{}}
\toprule
Configuration & RPDE$\downarrow$ & $\alpha$ & $\cos\theta\uparrow$ & $\kappa\downarrow$\\
\midrule
Full Model & \textbf{0.471} & 0.901 & \textbf{0.884} & \textbf{0.455}\\
w/o Light & 1.160 & 0.242 & 0.269 & 0.785\\
w/o Reference & 1.004 & 0.794 & 0.649 & 0.970\\
w/o both & 1.459 & 0.300 & 0.205 & 1.164\\
\bottomrule
\end{tabular*}
\end{table}

\begin{figure*}[t]
\centering
\setlength{\tabcolsep}{2pt}
\begin{tabular}{cccc}
{\small Light position} & {\small Light color} & {\small Intensity} & {\small Lamp composition}\\[2pt]
\includegraphics[width=0.23\textwidth,viewport=0 0 1280 704,clip]{fig/results/20261113/position_uppermleft.png} &
\includegraphics[width=0.23\textwidth]{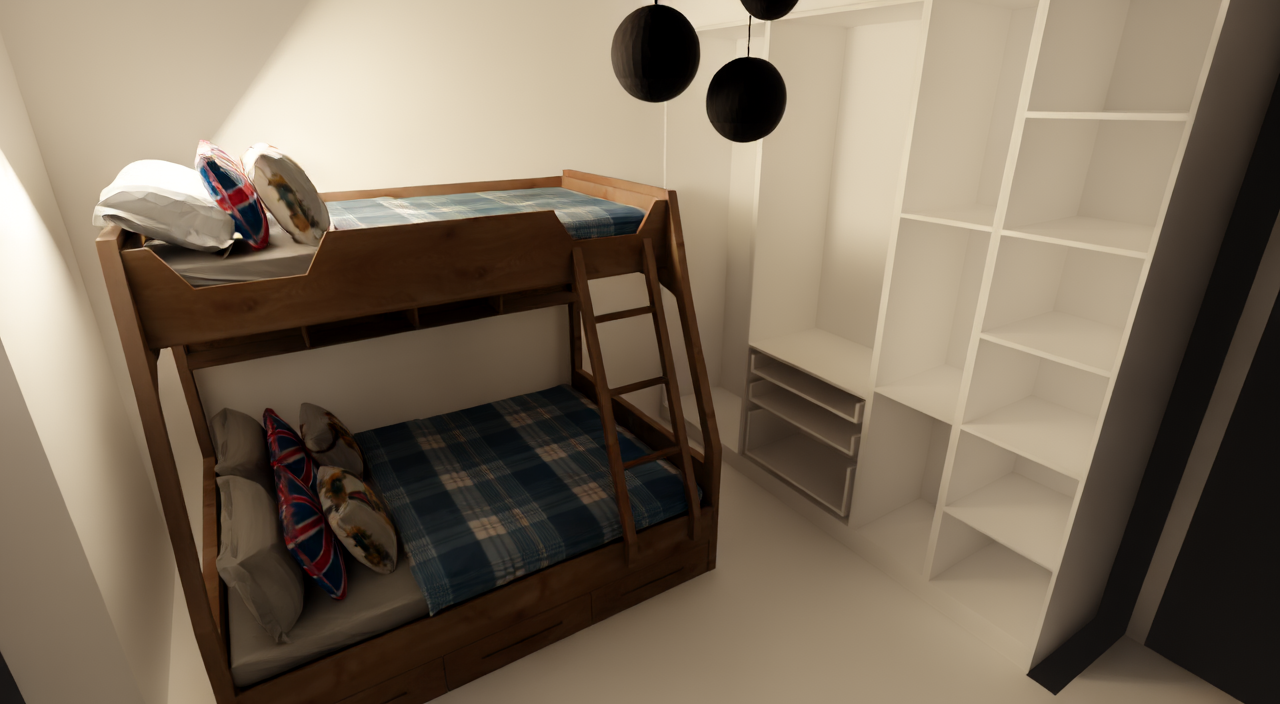} &
\includegraphics[width=0.23\textwidth]{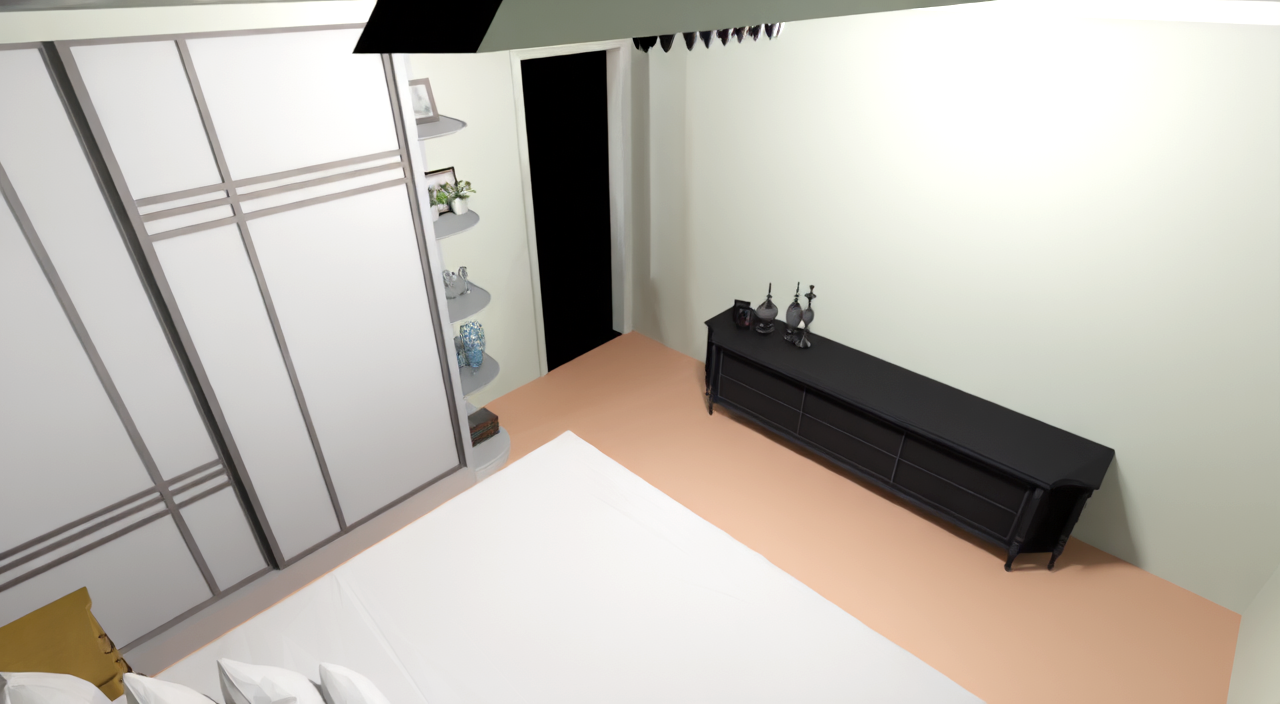} &
\includegraphics[width=0.23\textwidth]{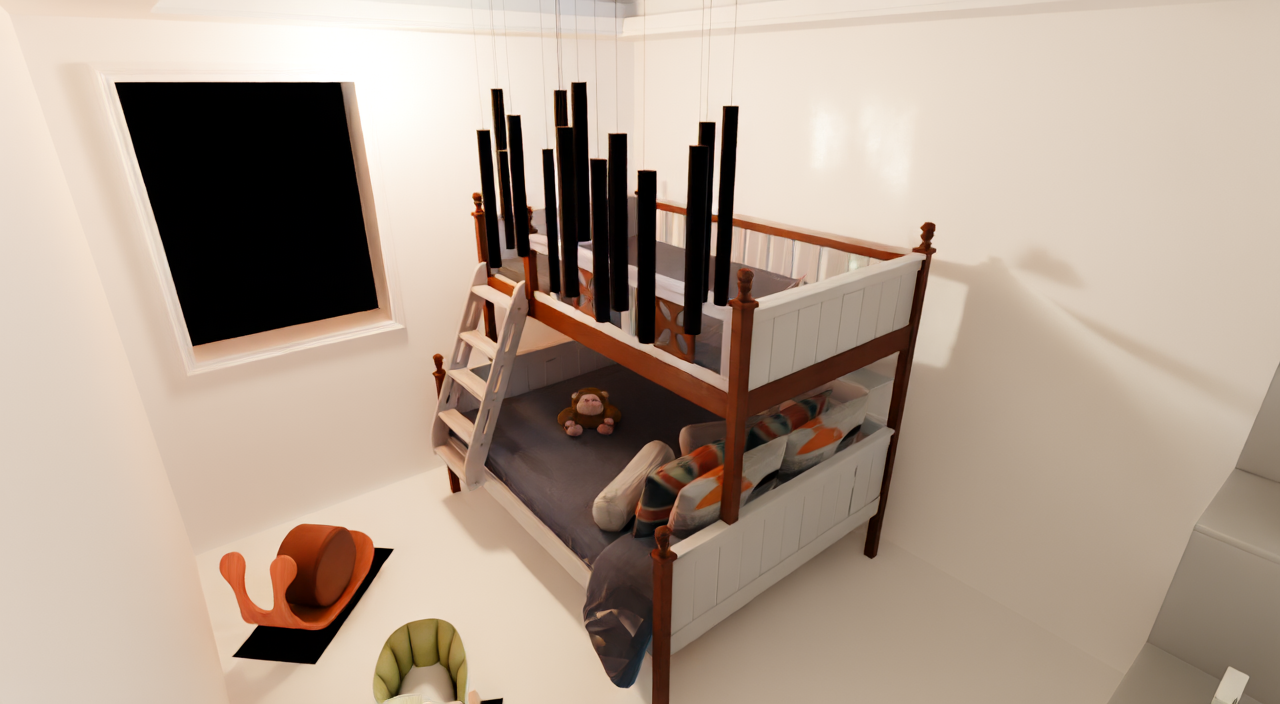}\\
{\scriptsize Upper left} & {\scriptsize Warm} & {\scriptsize High} & {\scriptsize Warm only}\\[3pt]
\includegraphics[width=0.23\textwidth,viewport=0 0 1280 704,clip]{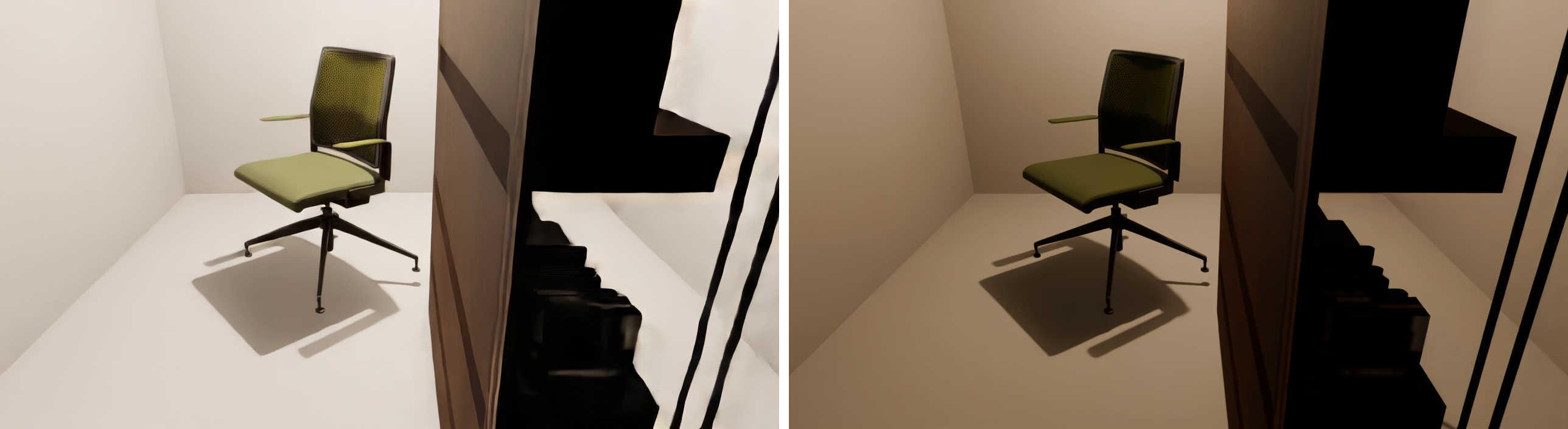} &
\includegraphics[width=0.23\textwidth]{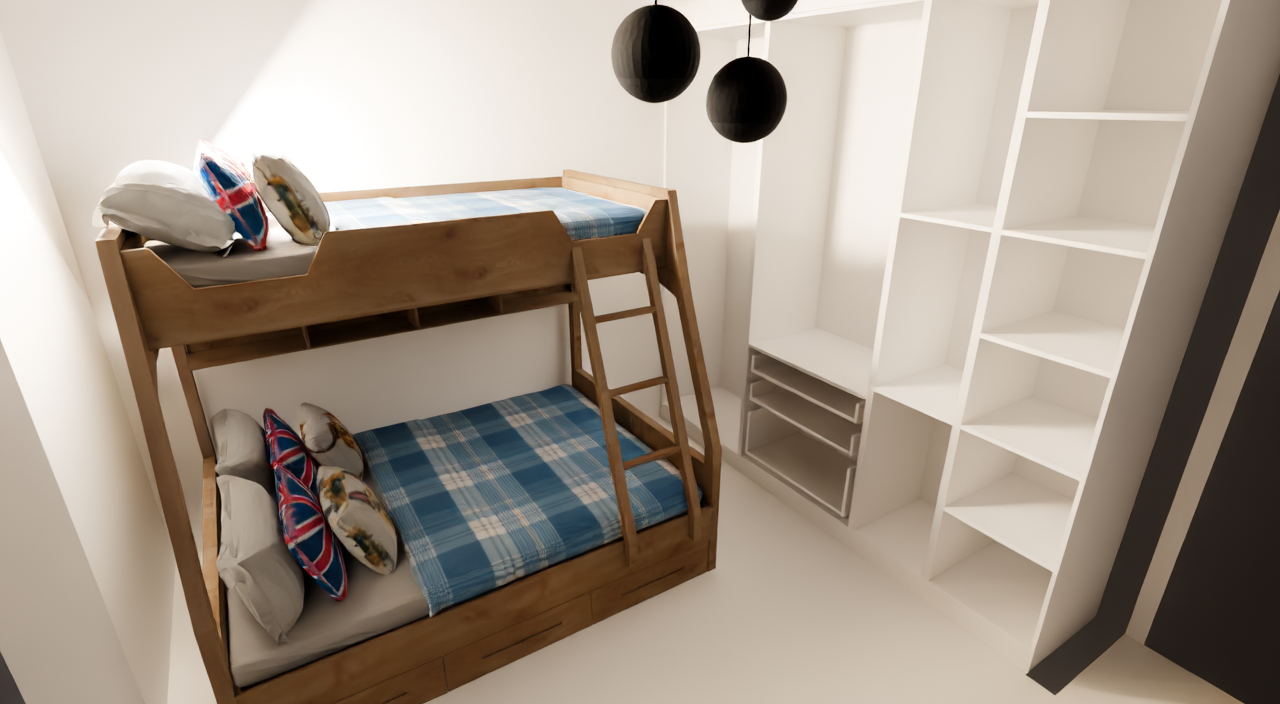} &
\includegraphics[width=0.23\textwidth]{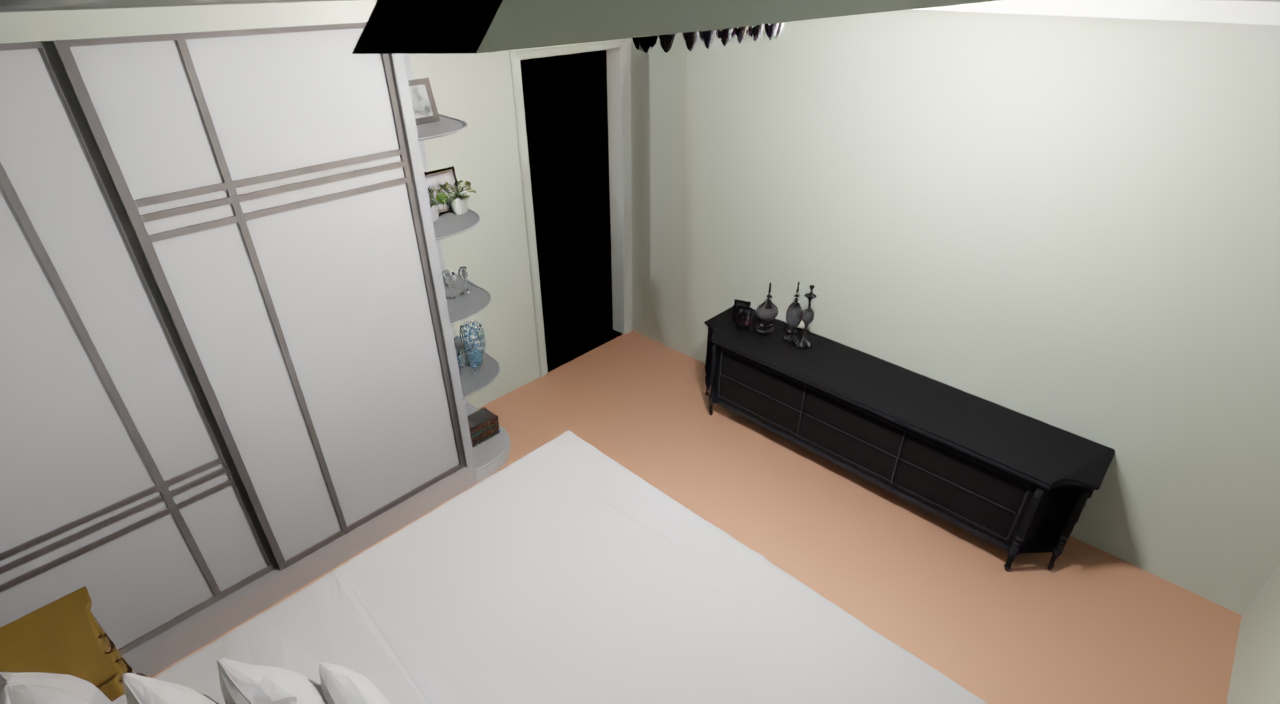} &
\includegraphics[width=0.23\textwidth]{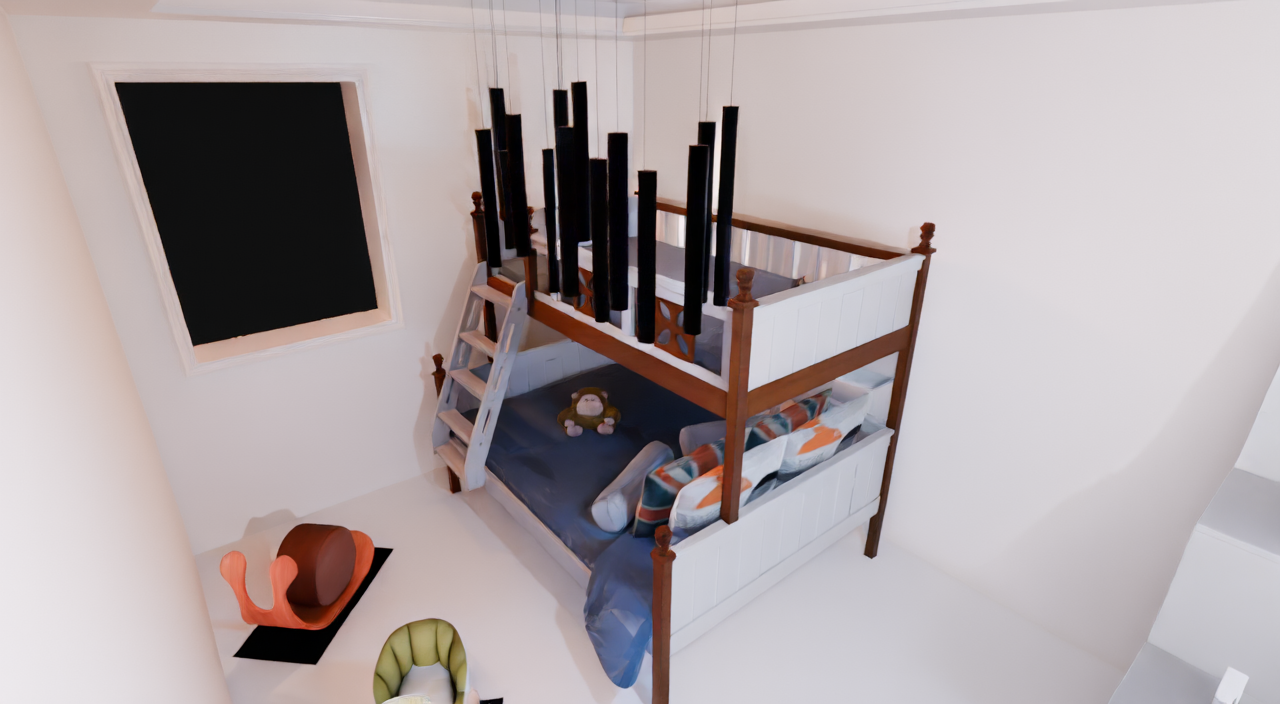}\\
{\scriptsize Center} & {\scriptsize Neutral} & {\scriptsize Medium} & {\scriptsize Cool only}\\[3pt]
\includegraphics[width=0.23\textwidth,viewport=0 0 1280 704,clip]{fig/results/20261113/position_uppermright.png} &
\includegraphics[width=0.23\textwidth]{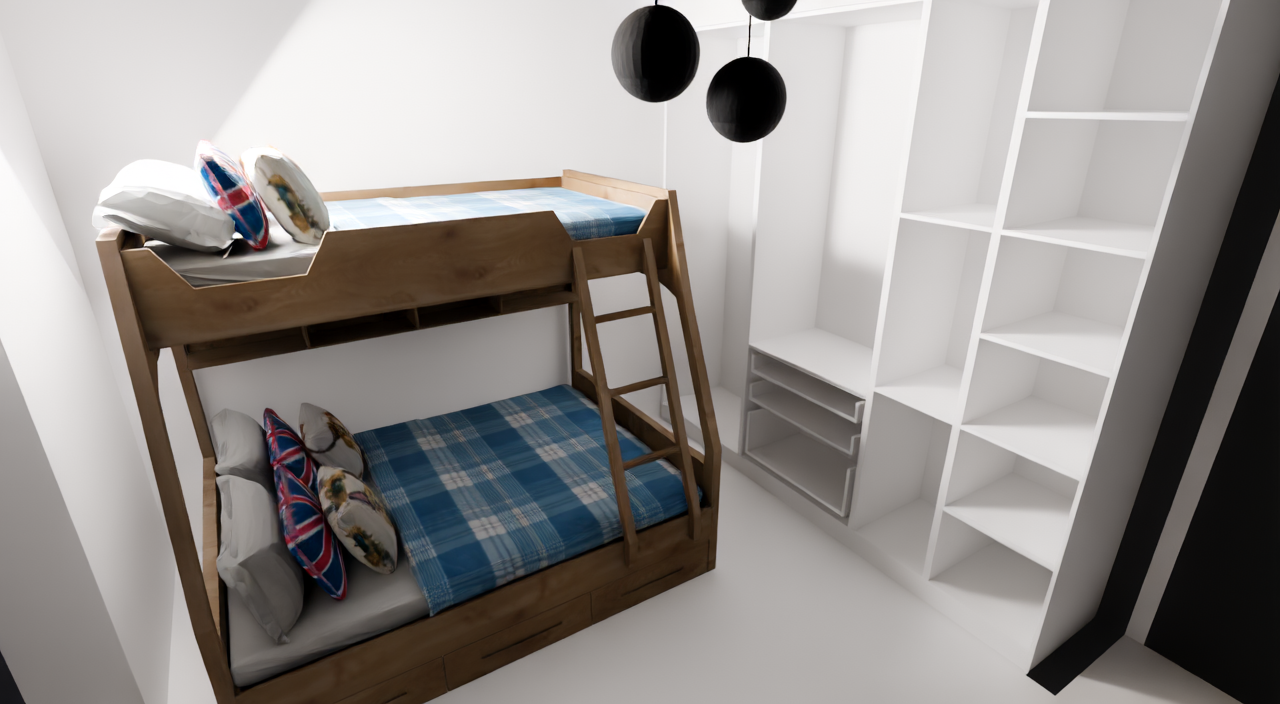} &
\includegraphics[width=0.23\textwidth]{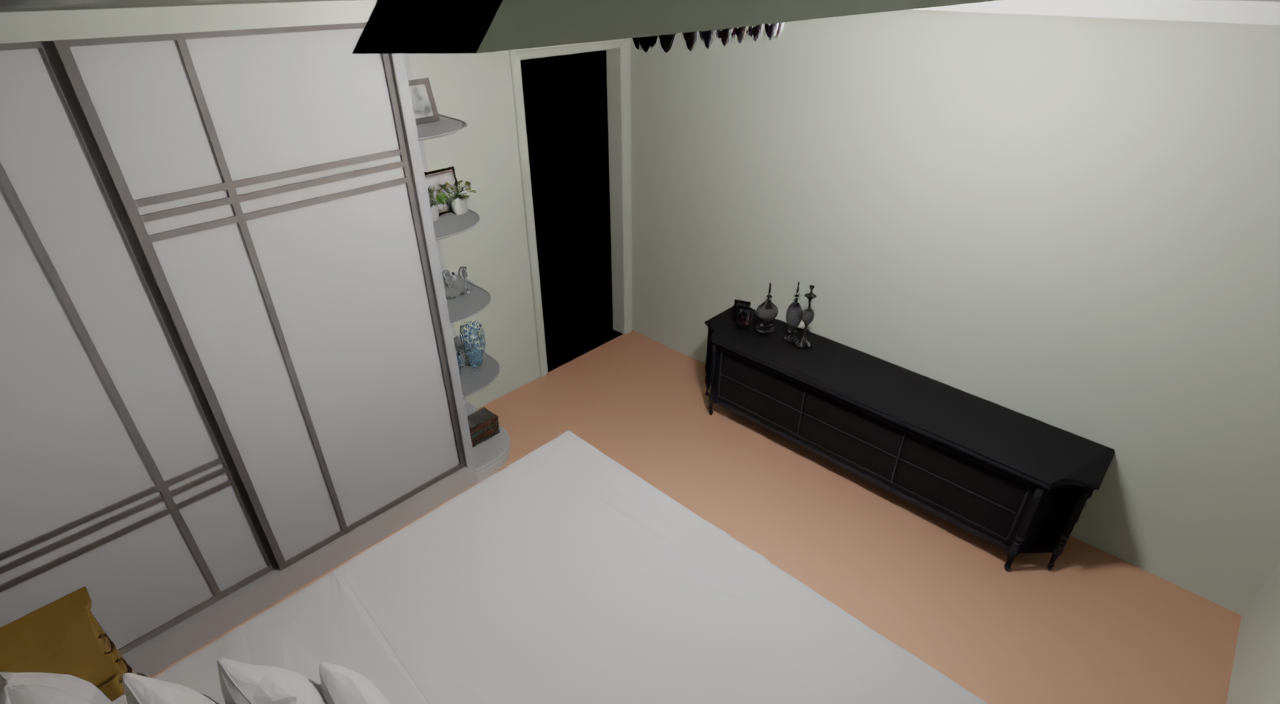} &
\includegraphics[width=0.23\textwidth]{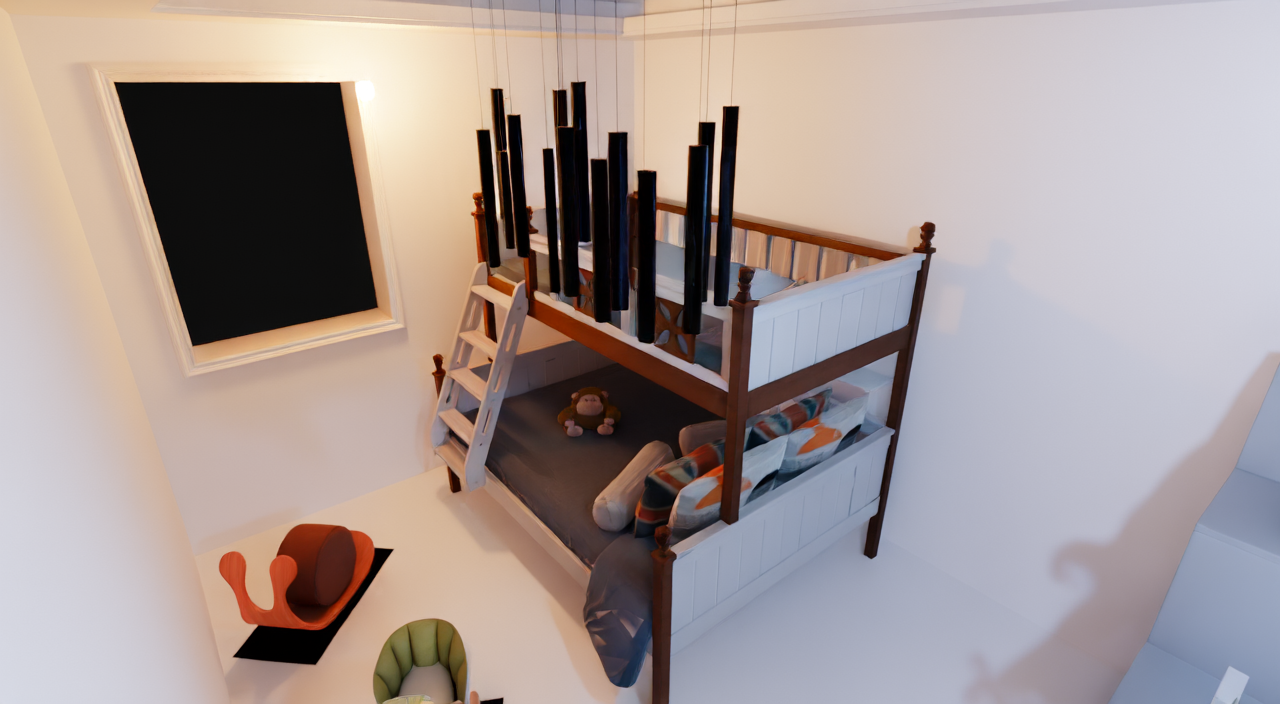}\\
{\scriptsize Upper right} & {\scriptsize Cool} & {\scriptsize Low} & {\scriptsize Both on}\\
\end{tabular}
\caption{CG-like editing operations through the Light-layer interface.
The four columns show position, color, intensity, and warm/cool lamp
composition edits in four held-out scenes. Rows show three settings for each
operation. All panels use predicted $E/\pi$.}
\label{fig:qualcontrol}
\end{figure*}

\begin{figure*}[t]
\centering
\setlength{\tabcolsep}{2pt}
\newlength{\lfsuitepanelwidth}
\setlength{\lfsuitepanelwidth}{\dimexpr(\textwidth-8\tabcolsep)/5\relax}
\begin{tabular*}{\textwidth}{@{\extracolsep{\fill}}ccccc@{}}
{\scriptsize Area (cool)} & {\scriptsize Area (overhead)} &
{\scriptsize Directional} & {\scriptsize Sun + sky} & {\scriptsize Ambient sky}\\[2pt]
\includegraphics[width=\lfsuitepanelwidth]{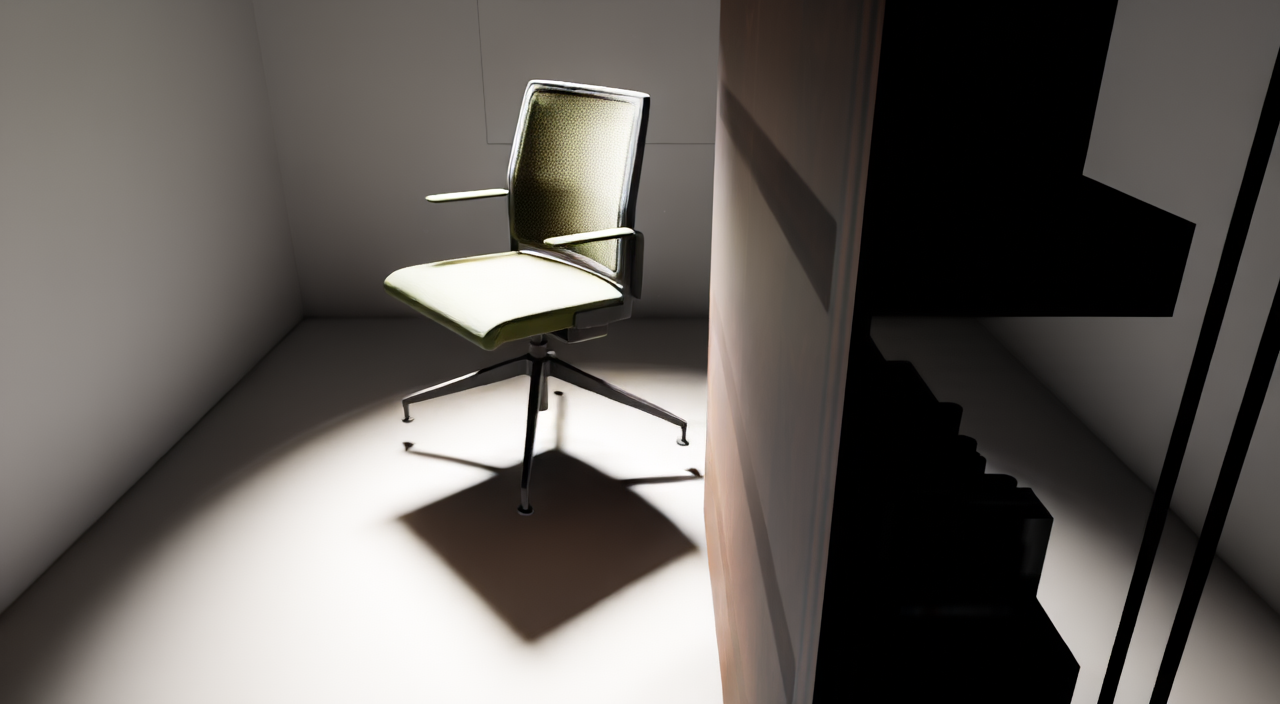} &
\includegraphics[width=\lfsuitepanelwidth]{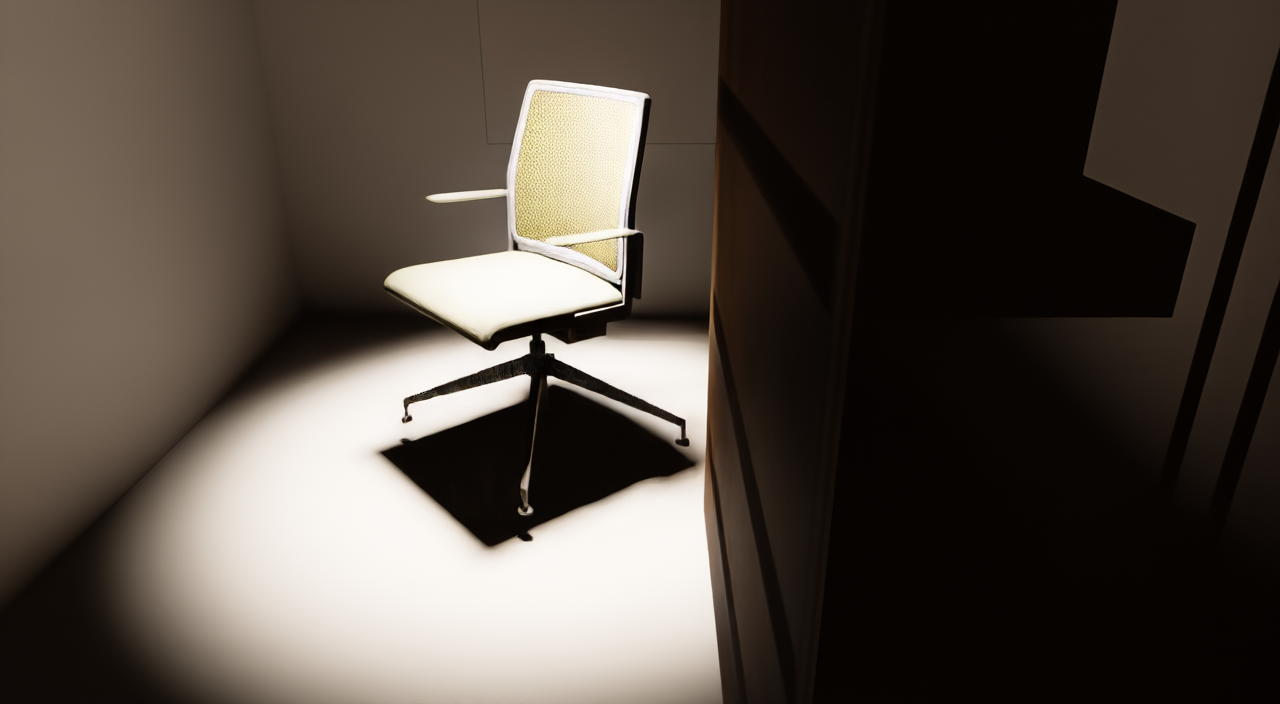} &
\includegraphics[width=\lfsuitepanelwidth]{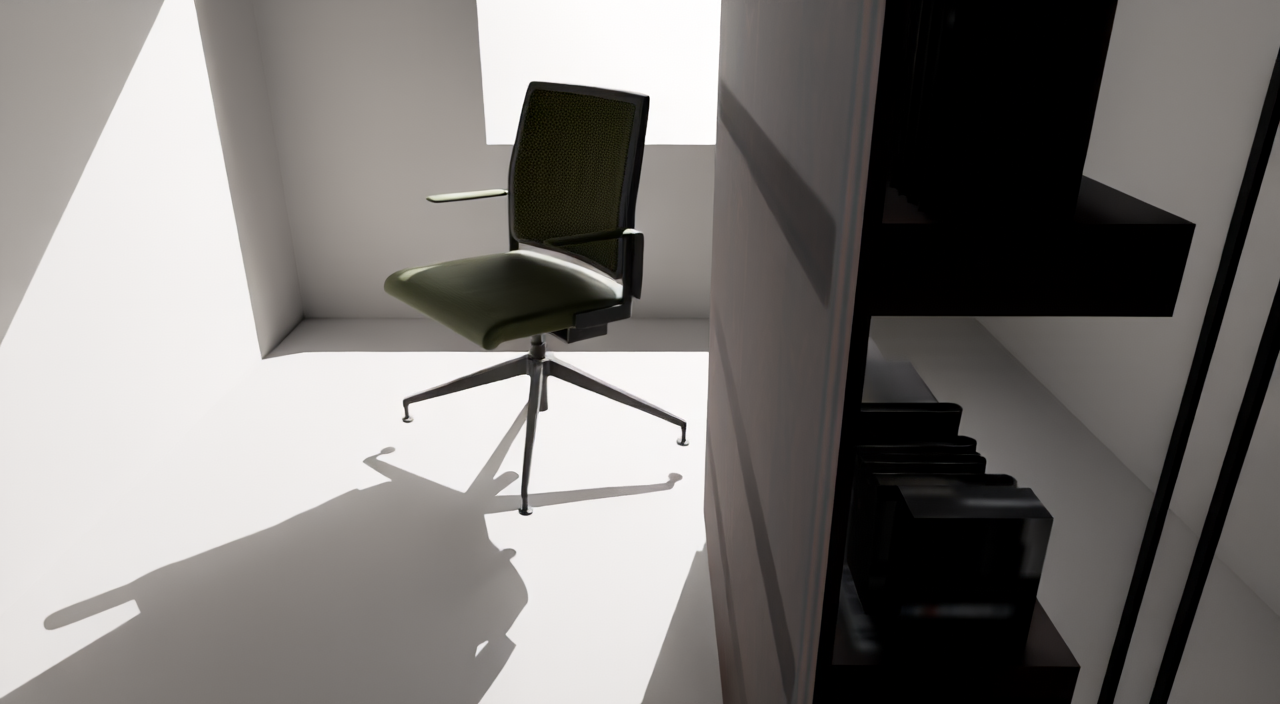} &
\includegraphics[width=\lfsuitepanelwidth]{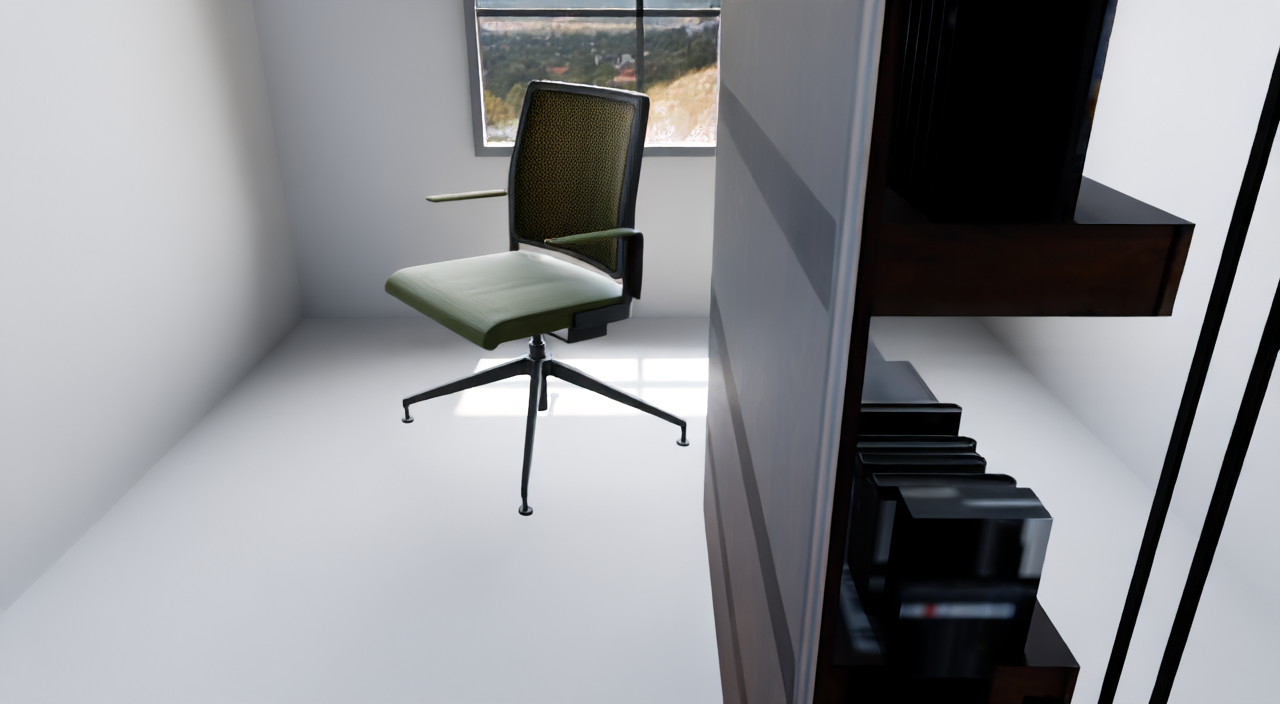} &
\includegraphics[width=\lfsuitepanelwidth]{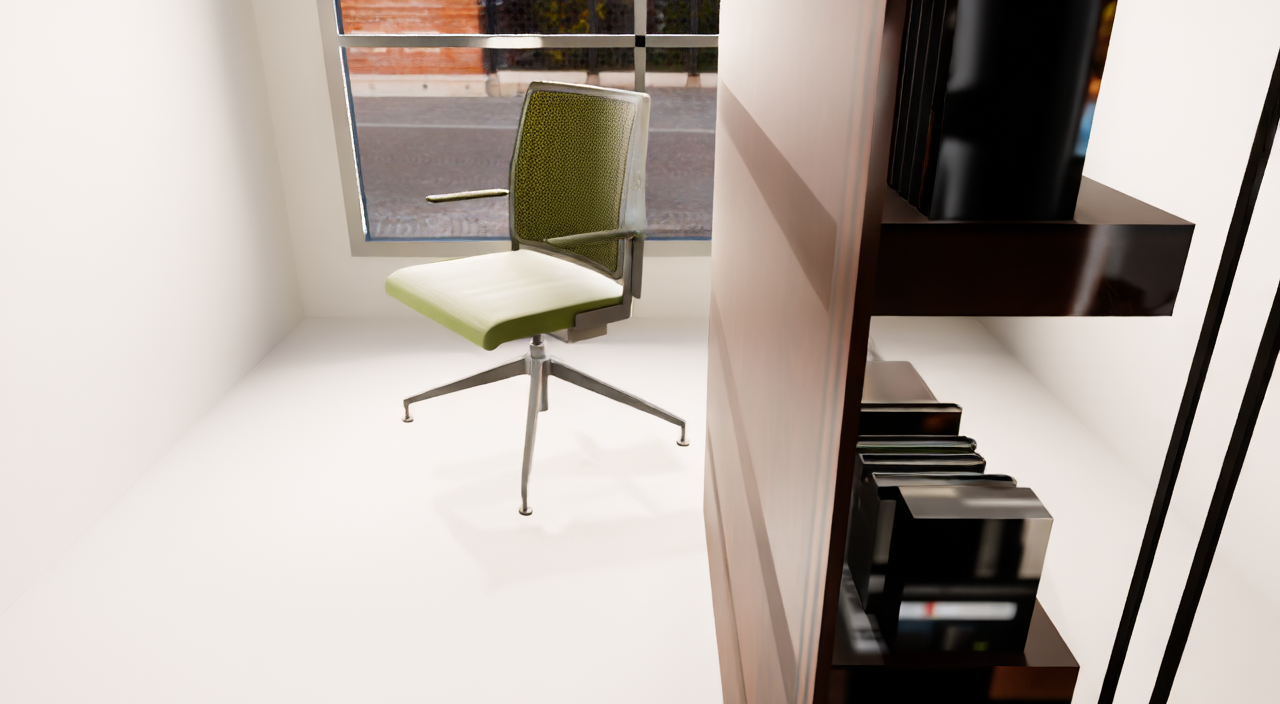}\\
\end{tabular*}
\caption{CG-like control across emitter configurations. Area emitters,
aperture-shaped directional light, sun with sky, and ambient sky are
expressed through the same surface-response interface and consumed by one
video generator. Sun + sky and Ambient sky use rendered $E/\pi$.
All other panels use predicted $E/\pi$. Geometry and camera are shared.}
\label{fig:lighting-suite}
\end{figure*}

\begin{figure*}[t]
\centering
\setlength{\tabcolsep}{2pt}
\newlength{\lfrealpanelwidth}
\setlength{\lfrealpanelwidth}{\dimexpr(\textwidth-6\tabcolsep)/4\relax}
\begin{tabular*}{\textwidth}{@{\extracolsep{\fill}}cccc@{}}
{\small Source} & {\small Estimated depth} & {\small Predicted Light layer} & {\small Relit output}\\[2pt]
\includegraphics[width=\lfrealpanelwidth]{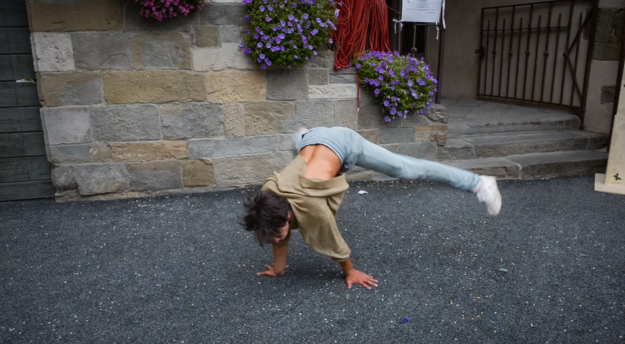} &
\includegraphics[width=\lfrealpanelwidth]{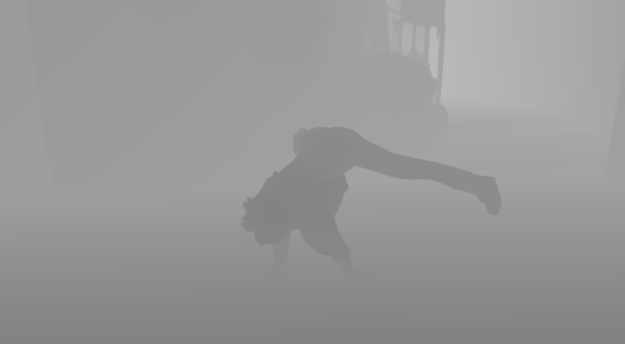} &
\includegraphics[width=\lfrealpanelwidth]{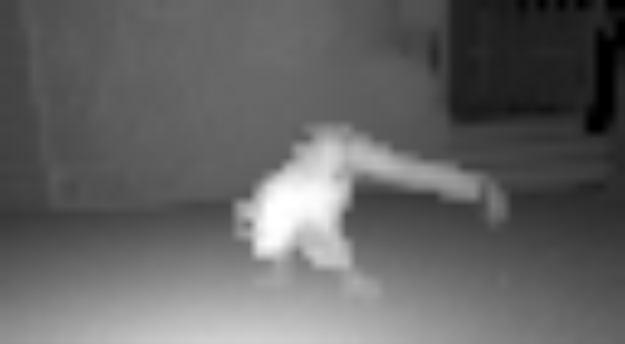} &
\includegraphics[width=\lfrealpanelwidth]{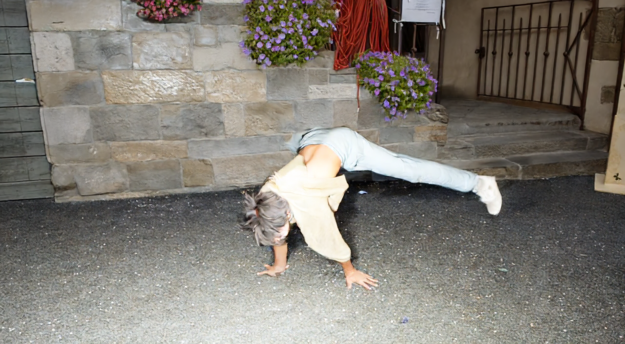}\\[2pt]
\includegraphics[width=\lfrealpanelwidth]{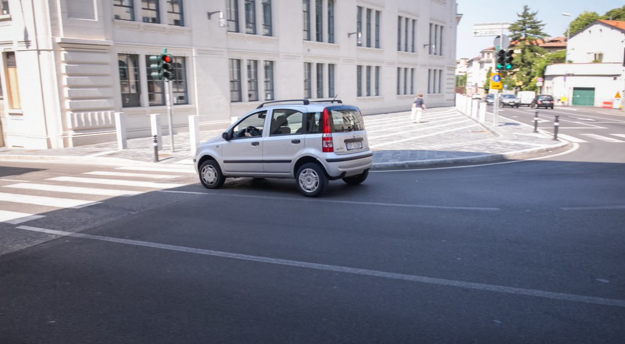} &
\includegraphics[width=\lfrealpanelwidth]{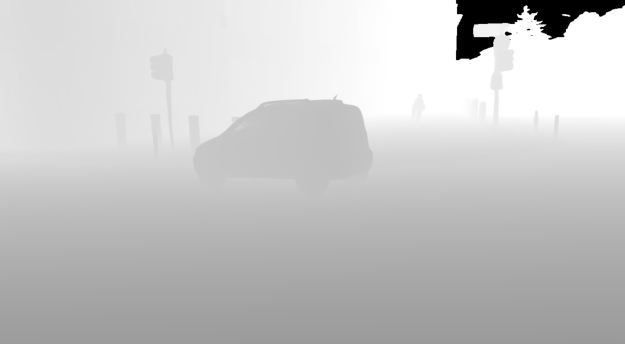} &
\includegraphics[width=\lfrealpanelwidth]{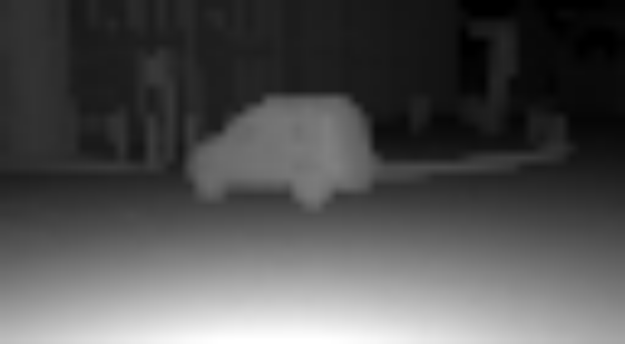} &
\includegraphics[width=\lfrealpanelwidth]{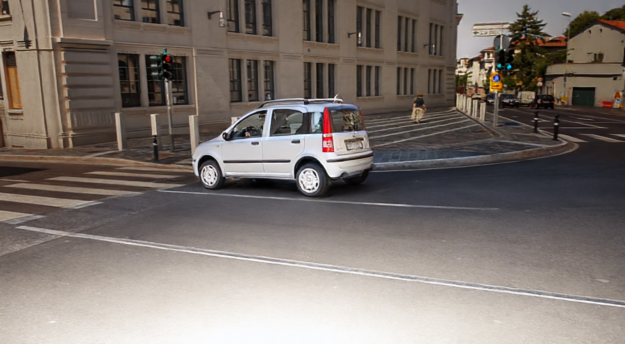}\\[2pt]
\end{tabular*}
\caption{Zero-shot real-video relighting with synthetic-trained LumiField.
Rows: \emph{breakdance-flare} and \emph{car-shadow} from DAVIS~\cite{perazzi2016davis}. Predicted Light layers
guide localized illumination changes on the dancer and foreground road.}
\label{fig:real-transfer-main}
\end{figure*}

\paragraph{Comparison with existing methods.}
LumiField achieves 17.60\,dB PSNR, exceeding LiveLight by 5.41\,dB,
and the highest SSIM (0.737) in Table~\ref{tab:main}.
Its normalized temporal-difference error is also lowest: 0.878 versus
DiffusionRenderer's 1.491. Figure~\ref{fig:qualcomparison} compares
illumination, shadows, and appearance under matched light setups.

From each target setup, we derive an environment-map proxy for
DiffusionRenderer, alongside geometry. LiveLight receives depth,
projected light positions, colors, and normalized brightness converted
from absolute light power in watts. IC-Light uses text,
optionally with gradients (A) or MPLI-derived images (B). LightCtrl receives
projected trajectories and text. Light-A-Video receives coarse directions and text.
We use official inference implementations with dataset-specific input
conversion. Material proxies and conversion
parameters are detailed in the Appendix. LumiField uses predicted Light layers.

\paragraph{Lighting adherence.}
LumiField's RPDE (0.471) is over 50\% below the best baseline,
IC-Light-B (1.046), which delivers little change ($\alpha=0.065$).
LiveLight and LightCtrl have larger orthogonal errors
($\kappa=1.166$, $2.106$). LumiField combines strong target progress
($\alpha=0.901$) with limited off-target variation ($\kappa=0.455$).

\subsection{Effectiveness of Surface-Response Conditioning}
\label{sec:transfer}

\paragraph{Light-condition ablation.}
Table~\ref{tab:fieldproviders} compares direct geometry, four-plane MPLI,
and rendered or predicted surface responses on the same test set as
Table~\ref{tab:main}. The routes use equal
generation-tower training budgets. Geometry and MPLI conditions are analytic.
Both $E/\pi$ sources improve target-aligned change and off-target deviation.
Predicted fields nearly double direct geometry's $\alpha$ (0.445 to 0.901)
and reduce $\kappa$ by 48\% (0.873 to 0.455). Rendered fields reach
$\alpha=0.916$, $\kappa=0.421$. Both field sources also outperform MPLI
on these lighting diagnostics.
These results support resolving illumination before video synthesis.
Predicted fields also improve PSNR by 1.88\,dB over direct geometry and
7.00\,dB over MPLI.

\paragraph{Rendered versus predicted fields.}
With generation conditions otherwise fixed, predicted fields retain
most target-aligned progress ($\alpha$: 0.901 versus 0.916, RPDE: 0.471
versus 0.430). Yet PSNR drops from 19.67 to 17.60\,dB: similar lighting
adherence leaves a 2.07\,dB pixel-reconstruction gap to rendered conditions.

\paragraph{Lighting and source-video paths.}
Table~\ref{tab:back-ablation} tests the trained LumiField's dependence on
its lighting and reference paths by removing each branch's conditioning.
Removing the light condition adapter lowers PSNR by 4.88\,dB and
$\alpha$ from 0.901 to 0.242, showing dependence on the lighting path.
Removing the reference adapter retains $\alpha=0.794$ but raises
$\kappa$ from 0.455 to 0.970.
The native source-first-frame anchor remains active in all ablations.
Its clamped prefix is discarded before output and scoring.
Removing both adapters produces RPDE 1.459 and PSNR
below source copy.

\paragraph{Construction design.}
Table~\ref{tab:front-ablation} tests construction design. Pair loss raises
correlation from 0.834 to 0.856 while increasing log-RMSE from 0.1995 to
0.2011 (0.8\%). We accept this small absolute-error increase to prioritize
correlated lighting responses across held-out scenes. The Appendix reports
per-seed results and standard deviations.
Ablations degrade prediction. Scene memory and its dependent
visibility branch are removed jointly.

\subsection{CG-like Lighting Control}
\label{sec:control}

Explicit light setups control the video generator through one surface-aligned
Light layer, without a new appearance reference or text prompt for each edit.

\paragraph{Editing operations.}
Figure~\ref{fig:qualcontrol} edits position, color, intensity, and lamp
composition in held-out scenes. Lights move across surfaces, change color
and strength, and combine warm and cool lamps into joint spatial patterns.

\paragraph{Emitter configurations.}
Figure~\ref{fig:lighting-suite} uses predicted fields for area and directional
lights. Sun + sky and Ambient sky use rendered fields, testing the shared
interface and generator across emitter configurations rather than the
construction tower's zero-shot emitter generalization.
Appendix shows moving-light sequences and field-strength response.

\subsection{Transfer to Captured Videos}
\label{sec:real-transfer}

Figure~\ref{fig:real-transfer-main} applies both synthetic-trained towers
without real-video fine-tuning, using estimated depth, albedo, and normals.
MoGe-2 estimates focal length and field of view. A static camera has identity
camera-to-scene poses. Metric lights use camera coordinates.
Predicted fields localize illumination on the dancer and foreground road,
guiding corresponding changes in the generated appearance.
The Appendix shows all seven examples.

\subsection{RPDE Validation}
\label{sec:metricvalidation}

Photometric shortcuts improve reconstruction without delivering spatial
lighting changes. A per-frame affine fit, $I_B\approx g_c I_A+b_c$, improves
PSNR by 4.13\,dB on average, yet yields $\alpha=0.243$ and RPDE 0.859.
One frame gains 11.6\,dB with $\alpha=0.010$ and RPDE 1.006, exposing
failed lighting change behind a large reconstruction gain.

Raw, exposure-projected, albedo-projected, and normalized errors preserve
aggregate ordering across four output collections.
Exposure, albedo-direction, and isoluminant source controls score
mean RPDE 0.9962--1.0004, with $|\operatorname{mean}\alpha|\leq0.0085$.
These controls confirm RPDE's expected behavior under these
transformations. The Appendix details controls, projection energy,
and interpolation tests.

\section{Limitations}
\label{sec:limitations}

Construction depends on scene geometry and light parameters. Depth-scale
errors alter source--surface distances and illumination falloff.
The diffuse Light layer leaves material-dependent specular appearance
to the video generator and source context. RPDE measures projected
log-luminance changes in aligned frames with albedo information. Absolute
exposure, chromatic fidelity, and motion consistency require separate evaluation.
Under extreme high-contrast lighting, LumiField tends to soften the
requested contrast, producing milder illumination than intended.

\section{Conclusion}
\label{sec:conclusion}

LumiField enables CG-like light-setup editing through a unified $E/\pi$
surface-response interface and decoupled optimization. Independently supervised
construction and source-conditioned
synthesis let one generator support position, color, intensity, composition,
and varied emitters. Matched comparisons and control experiments validate
the interface. RPDE assesses adherence.
\label{sec:conclusion-end}

\section*{LLM Usage Statement}
OpenAI Codex was used for LaTeX typesetting, manuscript drafting,
wording refinement, and revision. OpenAI ChatGPT assisted with manuscript
review. Pi assisted with experiment monitoring.

\end{document}